\documentclass[letterpaper]{article} 
\usepackage{aaai2027}  
\usepackage[hyphens]{url}  
\usepackage{graphicx} 
\usepackage{natbib}  
\usepackage{caption} 
\usepackage{amssymb}
\usepackage{amsmath}
\usepackage{multirow}
\usepackage{booktabs}
\usepackage{makecell}

\title{Missing Modality Is Not Vital: Bidirectional Shared-Coordinate Imputation for Robust RGB-IR Detection}
\author{
    Chao Dong\textsuperscript{\rm 1}\equalcontrib,
    Xi Xu\textsuperscript{\rm 2}\equalcontrib,
    Song-Liang Pan\textsuperscript{\rm 1},
    Sichuang Li\textsuperscript{\rm 1},\\
    Bo-Wen Zhang\textsuperscript{\rm 1},
    Junran Peng\textsuperscript{\rm 1,3},
    Xiaobin Zhu\textsuperscript{\rm 1}\corresponding,
    Xu-Cheng Yin\textsuperscript{\rm 1}
}
\affiliations{
	\textsuperscript{\rm 1}School of Computer \& Communication Engineering, University of Science and Technology Bei{}jing, Bei{}jing 100083, China\\
	\textsuperscript{\rm 2}China Satellite Communications Co., Ltd., Bei{}jing 100190, China\\
	\textsuperscript{\rm 3}Shunde Innovation School, University of Science and Technology Bei{}jing, Foshan 528399, China\\
    \{dongchao, pansl, m202421040\}@xs.ustb.edu.cn, xuxi@chinasatcom.com\\
    \{bowenzhang, pengjunran, zhuxiaobin, xuchengyin\}@ustb.edu.cn
}

\begin{document}
	
\maketitle

\begin{abstract}
	
Conventional RGB-IR detectors benefit from complementary cross-modal information but often degrade dramatically when either modality is missing at inference. To recover a compatible representation pair within a unified detector, we propose Sparse-Coordinate Alignment and Imputation (SCAI). At each fusion scale, RGB and infrared features are encoded using a shared dictionary, producing a coefficient-mass pair for each modality. When both modalities are available, Shared-Dictionary Alignment Fusion (SDAF) fuses the observed pairs through a unified operator. When either modality is missing, Bidirectional Gated Cross-Modal Imputation (BiGCMI) recovers the absent pair from the available modality by predicting its coefficient code and adaptively calibrating the mass. The recovered pair is then fed into the same fusion process, allowing a single detector to handle Complete, Missing-IR, and Missing-RGB inputs without image reconstruction or condition-specific models. Experiments on four public benchmarks show that SCAI remains robust when either modality is missing and approaches dedicated unimodal detectors while preserving strong performance with complete inputs.

\end{abstract}
	
\section{Introduction}

\begin{figure}[t]
	\centering
	\includegraphics[width=\linewidth]{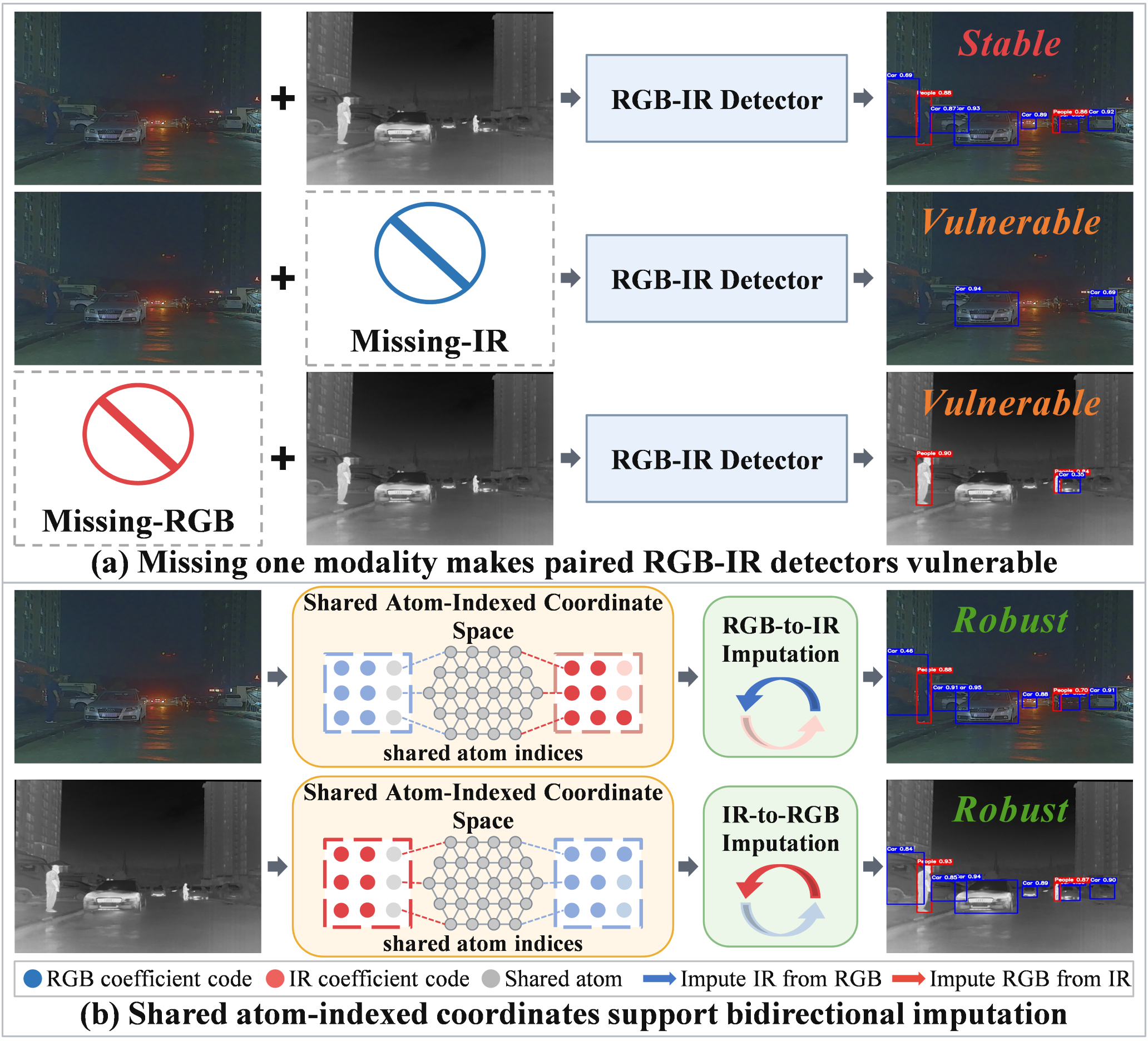}
	\caption{
		(a) Standard RGB-IR detectors rely on both streams and degrade when either is missing.
		(b) SCAI represents both modalities in a shared atom-indexed space and, when one is missing, imputes its coefficient code and calibrates its mass using the available stream in either direction.
	}
	\label{fig1}
\end{figure}

RGB-IR object detection leverages complementary visible and thermal cues to improve perception under challenging conditions~\cite{Liu_2022_CVPR}. Existing methods fuse paired RGB-IR inputs through probabilistic ensembling~\cite{chen2022multimodal}, cross-modal interaction~\cite{Kim_2024_CVPR}, or alignment-aware feature fusion~\cite{10669167}. As illustrated in Fig.~\ref{fig1}(a), when either modality is absent at inference, a feature-fusion RGB-IR detector no longer receives the representation pair required by its fusion module. This input mismatch disrupts the learned fusion process and can severely degrade performance~\cite{zhao2026towards}.

In real-world multimodal systems, one modality may be unavailable at inference, challenging robust detection~\cite{ma2022multimodal}. Existing methods generally either recover missing information in a predefined direction or adapt to available modalities without explicit recovery. Image translation typically targets thermal-to-visible conversion~\cite{wang2023tirdet,medeiros2024modality}, while cross-modal transfer and distillation use paired RGB-thermal data to support RGB-only inference~\cite{xu2017learning,liu2021deep}. Availability-aware methods instead adapt feature interaction to observed inputs without estimating absent features~\cite{aunet,yang2026modality}. CMVQ further constrains RGB-to-IR recovery with a codebook~\cite{lou2026infrared}. Despite these advances, bidirectional recovery in a representation compatible with one task-trained fusion operator remains underexplored.

Detector-level recovery requires both an estimate of the missing representation and compatibility with task-trained fusion. Common two-stream RGB-IR detectors align or fuse modality-specific features at spatial and feature levels~\cite{tsfadet,oafa}, but their channels lack cross-modal correspondence. Availability-aware methods, in turn, define no explicit target for the missing representation. Explicit cross-modal coordinates~\cite{fang2022learning} let a predicted representation be supervised by its observed counterpart and consumed by one fusion operator.

To address this challenge, we propose Sparse-Coordinate Alignment and Imputation (SCAI). At each fusion scale, SCAI represents RGB and infrared features as coefficient-mass pairs over a shared dictionary. This construction establishes a shared atom-indexed coordinate space for both modalities. Within this space, Shared-Dictionary Alignment Fusion (SDAF) combines the selected RGB and infrared coefficient-mass pairs. The fused coefficient representation is subsequently decoded into detection features. For missing inputs, Bidirectional Gated Cross-Modal Imputation (BiGCMI) predicts the missing coefficient code from the available modality. It then calibrates the corresponding mass, controlling the contribution of the imputed representation during fusion. Through pair substitution, a single detector handles Complete, Missing-IR, and Missing-RGB inputs using the same SDAF pathway without image reconstruction or condition-specific models.

Our main contributions are summarized as follows:
\begin{itemize}
	\item We propose a detector-level shared representation of atom-indexed coefficient and mass pairs, supporting compatibility between RGB and infrared modalities.

	\item We propose SDAF, a unified coefficient-level fusion operator that integrates observed and imputed coefficient-mass pairs through the shared coordinate space.

	\item We propose BiGCMI, which recovers missing coefficient-mass pairs in both directions by predicting coefficient codes and adaptively calibrating their masses.

	\item Extensive evaluations across four benchmarks demonstrate that SCAI remains robust under missing-modality conditions while preserving Complete performance.
\end{itemize}

\section{Related Work}
	
\subsection{Multimodal Object Detection}

Building on advances in visual detection~\cite{zhang2020drrg}, RGB-IR object detection commonly adopts two-branch networks with feature-level fusion~\cite{halfwayfusion,gaff}. Representative designs include attention-based interaction~\cite{cft,icafusion,c2former}, state-space and frequency-aware fusion~\cite{fusionmamba,Wu2025}, and modality-specific feature learning~\cite{Zhao_2025_ICCV}. A parallel line addresses cross-modal misalignment through transformation estimation, common-subspace offset modeling, and deformable alignment and fusion~\cite{tsfadet,oafa}, while optical flow estimates dense per-pixel correspondence~\cite{morimitsu2025dpflow}. These methods generally assume that both streams remain available at inference.
	
\subsection{Missing-Modality Learning}

Missing modalities have been handled by hallucinating or distilling absent-stream features~\cite{hoffman2016learning,garcia2020learning}, imagining missing representations~\cite{zhao2021missing}, shared--specific modeling~\cite{wang2023multi}, Bayesian meta-learning, masked feature reconstruction, or mixtures of experts~\cite{ma2021smil,woo2023towards,cmoe}. For RGB-IR detection, CMVQ predicts discrete IR codebook indices from RGB for Missing-IR inference~\cite{lou2026infrared}. Without explicit recovery, AUNet~\cite{aunet} adapts cross-modal interaction to identified availability, and Scarf-DETR~\cite{yang2026modality} uses a modality-agnostic deformable-attention neck with pseudo-modality dropout. In contrast, our method imputes the absent coefficient--mass pair in either direction under paired-code supervision and fuses both pairs through one path.

\begin{figure*}[t]
	\centering
	\includegraphics[width=\textwidth]{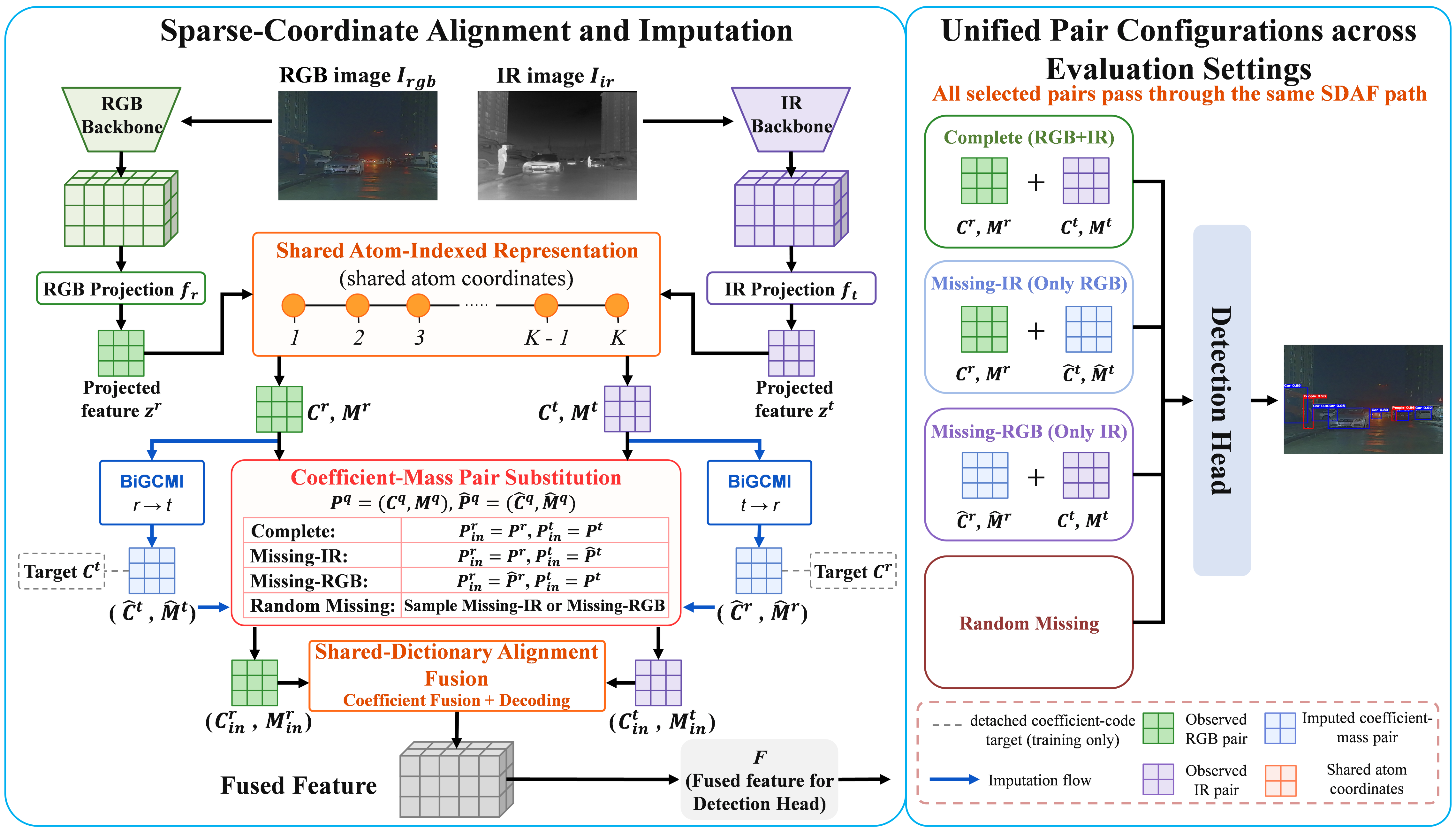}
	\caption{Overview of SCAI. At each fusion scale, a shared dictionary encodes RGB and infrared features into coefficient-mass pairs. BiGCMI imputes the missing code and calibrates its mass, and SDAF fuses the selected observed or imputed pairs into the detection feature $F$. The right panel shows pair selection for Complete, Missing-IR, and Missing-RGB, while Random Missing is a fixed mixture of the two missing states. All settings share the same SDAF and detection path.}
	\label{fig2}
\end{figure*}

\subsection{Dictionary Learning and Sparse Representation}

Dictionary learning represents signals as sparse linear combinations of learned dictionary atoms~\cite{ksvd}. Coupled and joint dictionary learning link sparse representations across related domains or modalities and have been applied to multi-focus image fusion~\cite{coupledsr}, cross-modal retrieval~\cite{slim2}, and multimodal medical image fusion~\cite{jointsparsefusion,zhang2023joint}. DCMIF~\cite{Zhang_2026_CVPR} maps visible and infrared images into a shared atom space and predicts pseudo-IR coefficients from visible coefficients for fused-image reconstruction. By contrast, our method factorizes detector-feature coefficients into a normalized code and a mass. The code is imputed in both directions against paired targets, while the mass is calibrated by the detection loss to weight fusion within one task-trained detection pathway.

\section{Method}

Figure~\ref{fig2} illustrates the overall framework of SCAI. At each fusion scale, a scale-specific dictionary shared by both modalities encodes RGB and infrared features as coefficient-mass pairs in a common atom-indexed space.
	
\subsection{Shared Atom-Indexed Representation}

At each fusion scale, modality-specific projections and a scale-specific dictionary shared across modalities encode backbone features into atom-indexed coefficient codes and mass maps for SDAF and BiGCMI.

\noindent\textbf{Modality Projection.}
Given RGB and infrared backbone features $x^{r}\in\mathbb{R}^{C_r\times H\times W}$ and $x^{t}\in\mathbb{R}^{C_t\times H\times W}$, modality-specific blocks $f_r$ and $f_t$ produce $z^{r}=f_r(x^{r})$ and $z^{t}=f_t(x^{t})$, where $z^{r},z^{t}\in\mathbb{R}^{d\times H\times W}$. Each block comprises a $1\times1$ convolution, normalization, and SiLU activation to adapt channel dimensions and modality-dependent feature statistics before shared-dictionary encoding.

\noindent\textbf{Sparse Encoding and Shared Coordinates.}
Let $D=[d_1,\ldots,d_K]^{\top}\in\mathbb{R}^{K\times d}$ denote the learnable dictionary shared across modalities, where each $d_k\in\mathbb{R}^{d}$ is a dictionary atom. For modality $q\in\{r,t\}$, the projected feature $z_u^{q}\in\mathbb{R}^{d}$ at spatial location $u$ yields normalized atom similarities and nonnegative activations:
\begin{equation}
	s_u^{q}
	=
	\bar{D}\bar{z}_u^{q},
	\qquad
	a_u^{q}
	=
	\operatorname{ReLU}
	\left(
	\frac{s_u^{q}}{\tau}-\rho
	\right).
\end{equation}
Here $\bar{D}$ is the row-normalized dictionary, $\bar{z}_u^{q}=z_u^{q}/\max(\lVert z_u^{q}\rVert_2,\epsilon)$, $\tau$ is a learnable positive temperature, and $\rho$ is a learnable nonnegative threshold applied to all atom responses.

Each activation vector is then parameterized by an aggregate coefficient mass and a normalized coefficient code:
\begin{equation}
	m_u^{q}
	=
	\mathbf{1}^{\top}a_u^{q},
	\qquad
	c_u^{q}
	=
	\frac{a_u^{q}}{m_u^{q}+\epsilon}.
	\label{eq:coefficient_mass_code}
\end{equation}
The threshold suppresses weak atom responses. The coefficient code represents normalized atom composition, whereas the mass serves as a modality-weighting signal rather than a reconstruction scale. The code is used for imputation, fusion, and decoding, while the mass determines the spatial modality weights in SDAF. Spatial encoding produces $(C^{q},M^{q})=\mathcal{E}(z^{q};D)$, where $C^{q}\in\mathbb{R}^{K\times H\times W}$ and $M^{q}\in\mathbb{R}^{1\times H\times W}$ form the coefficient-mass pair for modality $q$.

Because both modalities share the dictionary, the $k$-th channels of $C^{r}$ and $C^{t}$ refer to the same atom, defining a shared atom-indexed coordinate system. Detection supervision and coefficient-level regularization further encourage modality-consistent responses within this space. Since the mechanism aligns atom indices rather than spatial locations, it assumes spatially corresponding RGB and infrared feature maps and does not replace geometric registration.

\subsection{Shared-Dictionary Alignment Fusion}

Given the selected coefficient-mass pairs $(C_{\mathrm{in}}^{r},M_{\mathrm{in}}^{r})$ and $(C_{\mathrm{in}}^{t},M_{\mathrm{in}}^{t})$, SDAF receives one pair from each modality. It applies the same coefficient-level fusion whether both pairs are observed or one is imputed.

\noindent\textbf{Gated Coefficient Composition.}
The coefficient masses $M_{\mathrm{in}}^{r}$ and $M_{\mathrm{in}}^{t}$ serve as local modality-weighting signals and are converted into spatial weights:
\begin{equation}
	[w^{r},w^{t}]
	=
	\operatorname{softmax}_{\mathrm{mod}}
	\left(
			[M_{\mathrm{in}}^{r},M_{\mathrm{in}}^{t}]
		\right).
		\label{eq:sdaf_weights}
	\end{equation}
Here $w^{r},w^{t}\in\mathbb{R}^{1\times H\times W}$ and $w^{r}+w^{t}=1$ at each location. Then, SDAF forms a mass-guided coefficient composition:
\begin{equation}
	C^{\mathrm{sh}}
	=
	w^{r}\odot C_{\mathrm{in}}^{r}
	+
	w^{t}\odot C_{\mathrm{in}}^{t},
\end{equation}
where the weights are broadcast across dictionary-atom channels. To preserve atoms emphasized by either modality, SDAF also computes an element-wise maximum:
\begin{equation}
	C^{\max}
	=
	\max
	\left(
	C_{\mathrm{in}}^{r},
	C_{\mathrm{in}}^{t}
	\right).
\end{equation}
SDAF predicts an atom-indexed gate $\Gamma\in[0,1]^{K\times H\times W}$ from the channel-wise concatenation of $C_{\mathrm{in}}^{r}$, $C_{\mathrm{in}}^{t}$, $C^{\mathrm{sh}}$, and their discrepancy $\Delta=\lvert C_{\mathrm{in}}^{r}-C_{\mathrm{in}}^{t}\rvert$. The fused coefficient representation is:
\begin{equation}
	C^{\mathrm f}
	=
			(1-\Gamma)\odot C^{\mathrm{sh}}
		+
		\Gamma\odot C^{\max},
\end{equation}
where $\odot$ denotes element-wise multiplication. Since the gate operates over shared dictionary-atom channels, $C^{\mathrm f}$ remains in the common atom-indexed space.

\noindent\textbf{Feature Decoding.}
The fused coefficient representation is decoded with the normalized dictionary and projected to the detector feature dimension:
\begin{equation}
	F^{\mathrm{dict}}
	=
	h_{\mathrm{out}}
	\left(
	\operatorname{Norm}_{\mathrm{dec}}
	\left(
	\bar{D}^{\top}C^{\mathrm f}
	\right)
	\right),
\end{equation}
where $h_{\mathrm{out}}$ denotes a $1\times1$ projection-normalization-activation block. In parallel, SDAF retains available modality-specific features through a mass-weighted residual:
\begin{equation}
	F^{\mathrm{res}}
	=
	w^{r}\odot\tilde{x}^{r}
	+
	w^{t}\odot\tilde{x}^{t},
\end{equation}
where the weights are broadcast across feature channels. Here, $\tilde{x}^{q}$ denotes the detector-dimensional residual projection of $x^{q}$ and is set to zero when modality $q$ is missing. The residual branch therefore contains only observed dense features. Accordingly, SDAF decodes the fused coefficient representation directly, while the masses influence both coefficient composition and residual fusion through $w^{r}$ and $w^{t}$. The final detection feature is:
\begin{equation}
	F
	=
	\operatorname{Norm}_{\mathrm{out}}
	\left(
	\alpha F^{\mathrm{res}}
	+
	\beta F^{\mathrm{dict}}
	\right),
\end{equation}
where $\operatorname{Norm}_{\mathrm{dec}}$ and $\operatorname{Norm}_{\mathrm{out}}$ denote the decoded-feature and output normalization layers, respectively, and $\alpha$ and $\beta$ are learnable scalars.

\subsection{Bidirectional Gated Cross-Modal Imputation}

SDAF requires one coefficient-mass pair from each modality. When either RGB or infrared is unavailable, BiGCMI predicts the missing pair from the available modality in the shared atom-indexed space: its coefficient branch performs a spatially gated update of the available code, and its mass branch calibrates the available mass to control the imputed modality's contribution during SDAF. No missing image or dense feature map is generated. Two structurally identical imputers with independent parameters handle the RGB-to-IR and IR-to-RGB mappings and are trained jointly.

\noindent\textbf{Coefficient-Mass Prediction.}
For RGB-to-IR imputation, corresponding to the Missing-IR case, a lightweight imputer $\mathcal{I}_{r\rightarrow t}$ processes the RGB coefficient-code map $C^{r}$ using a $1\times1$ projection block followed by a depthwise $3\times3$ block. A proposal head predicts a coefficient update $U^{r\rightarrow t}$ and forms a nonnegative coefficient proposal:
\begin{equation}
	\widetilde{C}^{r\rightarrow t}
	=
	\left[
	C^{r}
	+
	\eta^{r\rightarrow t}U^{r\rightarrow t}
	\right]_{+},
\end{equation}
where $\eta^{r\rightarrow t}$ is a learnable direction-specific update coefficient, and $[\cdot]_{+}$ denotes ReLU. A parallel spatial-gate head predicts $G^{r\rightarrow t}\in[0,1]^{1\times H\times W}$, and the imputed infrared coefficient-code map is given by:
\begin{equation}
	\hat{C}^{t}
	=
	\mathcal{N}
	\left(
	(1-G^{r\rightarrow t})\odot C^{r}
	+
	G^{r\rightarrow t}\odot\widetilde{C}^{r\rightarrow t}
	\right).
\end{equation}
The spatial gate is broadcast across atom channels, and $\mathcal{N}(v)=v/(\mathbf{1}^{\top}v+\epsilon)$ normalizes coefficient vectors as in Eq.~\eqref{eq:coefficient_mass_code}. Whereas $\eta^{r\rightarrow t}$ scales the directional update globally, $G^{r\rightarrow t}$ controls its strength at each location.

Because SDAF derives spatial modality weights from coefficient masses, BiGCMI also calibrates the mass of the imputed modality. For RGB-to-IR imputation, a mass head $g_m^{r\rightarrow t}$ predicts a multiplicative calibration map:
\begin{equation}
	Q^{r\rightarrow t}
	=
	1
	+
	\gamma
	\tanh
	\left(
	g_m^{r\rightarrow t}(C^{r})
	\right),
	\qquad
	0<\gamma<1,
\end{equation}
which ensures $1-\gamma<Q^{r\rightarrow t}<1+\gamma$ element-wise. The calibrated infrared mass is then given by:
\begin{equation}
	\hat{M}^{t}
	=
			M^{r}\odot Q^{r\rightarrow t}.
		\label{eq:mass_calibration}
	\end{equation}
The IR-to-RGB direction is defined analogously, imputing $\hat{C}^{r}$ and calibrating $\hat{M}^{r}$ from $(C^{t},M^{t})$. Under Missing-IR, Eqs.~\eqref{eq:sdaf_weights} and~\eqref{eq:mass_calibration} give $w^{t}=\sigma\big(M^{r}\odot(Q^{r\rightarrow t}-1)\big)$. The calibrated mass thus acts as a task-trained fusion gate conditioned on the observed stream, with a bounded correction relative to its activation, rather than as a calibrated reliability estimate; the calibration head is optimized only through the detection objective.

The observed and imputed pairs are then routed to SDAF through deterministic pair substitution. For modality $q\in\{r,t\}$, let $P^{q}=(C^{q},M^{q})$ and $\hat{P}^{q}=(\hat{C}^{q},\hat{M}^{q})$ denote the observed and imputed coefficient-mass pairs, respectively. A binary indicator $\delta^{q}$ specifies whether modality $q$ is missing, with $\delta^{r}+\delta^{t}\leq1$. The pair supplied to SDAF is selected as:
\begin{equation}
	P_{\mathrm{in}}^{q}
	=
	(1-\delta^{q})P^{q}
	+
	\delta^{q}\hat{P}^{q},
	\qquad
	q\in\{r,t\}.
\end{equation}
Applied component-wise to the code and mass maps, the rule retains both observed pairs under Complete inputs and replaces only the unavailable pair otherwise; the resulting $P_{\mathrm{in}}^{r}$ and $P_{\mathrm{in}}^{t}$ are passed to SDAF. The two imputers are lightweight branches of one detector, and all states share its backbone, SDAF, and detection head.

\noindent\textbf{Training and Inference.}
SCAI is trained end-to-end with detection supervision, sparse-coordinate regularization, and bidirectional coefficient-code imputation. The imputation loss matches each predicted code to its stop-gradient observed target, while mass calibration is learned through the detection loss via the SDAF modality weights. During training, each sample is assigned to Complete, Missing-IR, or Missing-RGB, with the same state shared across fusion scales. The simulated missing stream is excluded from fusion and detection, while its observed coefficient code is used only by auxiliary training losses. At inference, modality availability determines pair substitution, allowing one checkpoint to handle all three states through the same SDAF pathway. Full objectives and implementation details are provided in the supplementary material.

\section{Experiments}

\subsection{Experimental Setup}

\begin{table*}[!t]
	\centering
	{\small
		\setlength{\tabcolsep}{7.8pt}%
		\begin{tabular}{@{}llccccccccc@{}}
			\toprule
			Method & Test Setting &  Car & Truck & Freight car & Bus & Van & mAP & mAP@0.5 & Params(M) & GFLOPs \\
			\midrule
			\multicolumn{11}{@{}l}{\textbf{(a) DroneVehicle-OBB}} \\[1pt]
			DDFD & \multirow{11}{*}{\shortstack{Complete \\ (RGB+IR)}} & 91.6 & 80.1 & \textbf{76.0} & 89.5 & 69.5 & -- & 81.3 & -- & -- \\
			E2E-MFD  & & 90.3 & 79.3 & 64.6 & 89.8 & 63.1 & -- & 77.4 & -- & -- \\
			$\text{DCMIF}^\star$	 & & 97.9 & 85.1 & 69.4 & \textbf{96.9} & 70.9 & 70.3 & 84.0 & 56.6 & 212.9 \\
			M$^2$D-LIF  & & 97.8 & 81.0 & 67.9 & 96.0 & 64.6 & 68.1 & 81.4 & \textbf{37.1} & -- \\
			$\text{DAMSDet}^\star$  & & 97.0 & 73.5 & 49.9 & 93.6 & 50.9 & 52.4 & 73.0 & 78.9 & 321.2 \\
			$\text{MFH-NAS}^\star$  & & 97.5 & 79.9 & 62.9 & 95.9 & 63.3 & 58.2 & 79.9 & 49.6 & 281.4 \\
			$\text{OAFA}^\star$  & & 97.7 & 81.8 & 62.5 & 96.0 & 63.9 & 65.6 & 80.4 & 57.3 & 217.3 \\
			$\text{CMVQ}^\star$ & & 96.8 & 80.3 & 60.1 & 96.1 & 64.4 & 57.2 & 79.6 & 55.1 & 207.8 \\
			$\text{AUNet}^\star$   & & 98.0 & 83.5 & 70.1 & 96.4 & 68.1 & 68.6 & 83.2 & 52.7 & 195.8 \\
			$\text{FD$^2$-Net}^\star$   & & 97.7 & 82.2 & 64.3 & 95.9 & 64.8 & 66.1 & 81.0 & 130.1 & 544.9 \\
			\textbf{Ours}	 & & \textbf{98.3} & \textbf{86.3} & 70.5 & \textbf{96.9} & \textbf{73.0} & \textbf{71.9} & \textbf{85.0} & 46.6 & \textbf{156.7} \\
			\midrule
			M$^2$D-LIF  & \multirow{10}{*}{Missing-IR} & 92.4 & 57.4 & 45.3 & 88.2 & 46.5 & -- & 66.0 & \textbf{37.1} & -- \\
			$\text{DCMIF}^\star$ & & 93.1 & 69.5 & 45.4 & 87.9 & 52.4 & 56.5 & 69.7 & 56.6 & 212.9 \\
			$\text{DAMSDet}^\star$  & & 76.8 & 47.3 & 23.2 & 45.3 & 30.6 & 29.9 & 44.7 & 78.9 & 321.2 \\
			$\text{MFH-NAS}^\star$  & & 88.0 & 62.9 & 38.4 & 79.8 & 47.7 & 43.7 & 63.4 & 49.6 & 281.4 \\
			$\text{OAFA}^\star$  & & 90.1 & 64.5 & 37.2 & 80.9 & 44.4 & 50.6 & 63.4 & 57.3 & 217.3 \\
			$\text{CMVQ}^\star$  & & 95.4 & 74.9 & 51.8 & 92.7 & 59.4 & 57.2 & 74.8 & 55.1 & 207.8 \\
			$\text{AUNet}^\star$   & & 90.1 & 65.6 & 41.9 & 76.8 & 49.8 & 51.8 & 64.8 & 52.7 & 195.8 \\
			$\text{FD$^2$-Net}^\star$   & & 90.6 & 64.7 & 38.9 & 80.7 & 46.4 & 51.1 & 64.3 & 130.1 & 544.9 \\
			$\text{RGB-only}^\star$ & & 97.1 & 79.5 & 59.7 & 95.5 & 59.9 & 62.5 & 78.3 & 26.7 & 86.6 \\
			\textbf{Ours}	 & & \textbf{96.5} & \textbf{76.3} & \textbf{53.5} & \textbf{93.9} & \textbf{60.9} & \textbf{60.6} & \textbf{76.2} & 46.6 & \textbf{156.7} \\
			\midrule
			$\text{DCMIF}^\star$  	 & \multirow{9}{*}{Missing-RGB} & 85.4 & 37.2 & 18.7 & 70.6 & 16.9 & 33.6 & 45.8 & 56.6 & 212.9 \\
			$\text{DAMSDet}^\star$  & & 62.5 & 39.6 & 32.3 & 72.0 & 28.1 & 30.3 & 46.9 & 78.9 & 321.2 \\
			$\text{MFH-NAS}^\star$  & & 63.4 & 17.9 & 23.7 & 61.3 &  9.8 & 22.9 & 35.2 & 49.6 & 281.4 \\
			$\text{OAFA}^\star$   	 & & 84.7 & 27.4 & 21.7 & 61.6 & 12.7 & 30.1 & 41.6 & 57.3 & 217.3 \\
			$\text{CMVQ}^\star$ 	 & & 75.4 & 24.6 &  9.7 & 48.8 & 8.8 & 18.7 & 33.4 & 55.1 & 207.8 \\
			$\text{AUNet}^\star$   & & 83.8 & 33.4 & 29.6 & 65.8 & 19.9 & 28.6 & 46.5 & 52.7 & 195.8 \\
			$\text{FD$^2$-Net}^\star$   & & 84.7 & 29.3 & 19.6 & 62.5 & 12.6 & 30.1 & 41.7 & 130.1 & 544.9 \\
			$\text{IR-only}^\star$ & & 94.8 & 75.9 & 61.6 & 93.3 & 60.7 & 59.4 & 77.2 & 26.7 & 86.6 \\
			\textbf{Ours}	 & & \textbf{93.2} & \textbf{77.2} & \textbf{62.1} & \textbf{92.6} & \textbf{61.7} & \textbf{59.5} & \textbf{77.3} & \textbf{46.6} & \textbf{156.7} \\
			\midrule
			\multicolumn{11}{@{}l}{\textbf{(b) DroneVehicle-HBB}} \\[1pt]
			$\text{Scarf-DETR}^\star$ & \multirow{2}{*}{\shortstack{Complete \\ (RGB+IR)}} & 96.7 & 82.8 & 64.9 & 91.6 & 67.5 & -- & 80.7 & 95.1 & 503.6 \\
			\textbf{Ours} & & \textbf{98.1} & \textbf{85.2} & \textbf{68.8} & \textbf{96.8} & \textbf{72.1} & -- & \textbf{84.2} & \textbf{45.9} & \textbf{157.8} \\
			\midrule
			$\text{Scarf-DETR}^\star$ & \multirow{2}{*}{Missing-IR} & 94.5 & 69.1 & 53.6 & 89.8 & 58.1 & -- & 73.1 & 95.1 & 503.6 \\
			\textbf{Ours} & & \textbf{95.8} & \textbf{74.7} & \textbf{65.9} & \textbf{91.5} & \textbf{59.7} & -- & \textbf{77.5} & \textbf{45.9} & \textbf{157.8} \\
			\midrule
			$\text{Scarf-DETR}^\star$ & \multirow{2}{*}{Missing-RGB} & 90.7 & 69.8 & 58.5 & 86.8 & 56.7 & -- & 72.5 & 95.1 & 503.6 \\
			\textbf{Ours} & & \textbf{91.5} & \textbf{75.8} & \textbf{60.1} & \textbf{90.6} & \textbf{58.6} & -- & \textbf{75.3} & \textbf{45.9} & \textbf{157.8} \\
			\bottomrule
		\end{tabular}
	}
	\caption{DroneVehicle at $640\times640$: (a) official OBB evaluation, with RGB-only/IR-only YOLOv11-L models trained with SCAI's recipe and excluded from bold; (b) HBB evaluation, with Scarf-DETR using its native Swin-L, Objects365+COCO initialization, and recipe. mAP: mAP@[0.5:0.95]; $^\star$: our re-implementation; others: original papers; ``--'': unavailable.}
	\label{tab:dronevehicle}
\end{table*}

\begin{table*}[!t]
	\centering
	{\footnotesize
	\setlength{\tabcolsep}{2.6pt}%
	\begin{tabular}{@{}lcccccccccccccccc@{}}
		\toprule
		\multirow{2}{*}{Method} & \multicolumn{4}{c}{M$^3$FD} & \multicolumn{4}{c}{DroneVehicle-OBB} & \multicolumn{4}{c}{VEDAI} & \multicolumn{4}{c}{LLVIP} \\
		\cmidrule(lr){2-5}\cmidrule(lr){6-9}\cmidrule(lr){10-13}\cmidrule(l){14-17}
		& Comp. & M-IR & M-RGB & RM & Comp. & M-IR & M-RGB & RM & Comp. & M-IR & M-RGB & RM & Comp. & M-IR & M-RGB & RM \\
		\midrule
		DCMIF      & 86.6 & 70.4 & 28.6 & 48.7 & 84.0 & 69.7 & 45.8 & 59.4 & 86.2 & 71.9 & 41.0 & 37.9 & 96.8 & 23.4 & 92.7 & 76.0 \\
		MFH-NAS    & 88.2 & 66.4 & 33.3 & 47.9 & 79.9 & 63.4 & 35.2 & 53.1 & 89.9 & 62.1 & 36.5 & 48.1 & 96.1 & 50.3 & 91.4 & 73.1 \\
		OAFA       & 83.6 & 27.1 & 37.7 & 31.5 & 80.4 & 63.4 & 41.6 & 52.8 & 87.8 & 64.3 & 43.8 & 53.2 & 97.6 & 26.2 & 93.7 & 62.5 \\
		CMVQ       & 78.9 & 77.8 & 38.4 & 53.7 & 79.6 & 74.8 & 33.4 & 53.6 & 88.3 & 73.8 & 30.5 & 51.6 & 91.7 & 60.4 & 59.3 & 61.9 \\
		AUNet      & 84.1 & 70.6 & 41.9 & 54.3 & 83.2 & 64.8 & 46.5 & 56.5 & 87.3 & 72.8 & 42.6 & 56.8 & 95.4 & 26.4 & 92.9 & 63.5 \\
		FD$^2$-Net & 83.5 & 52.8 & 37.6 & 39.3 & 81.0 & 64.3 & 41.7 & 53.7 & 83.7 & 54.1 & 29.3 & 40.2 & 96.2 & 37.8 & 91.9 & 67.2 \\
		\textbf{Ours} & \textbf{88.5} & \textbf{79.2} & \textbf{70.3} & \textbf{73.1} & \textbf{85.0} & \textbf{76.2} & \textbf{77.3} & \textbf{76.8} & \textbf{92.3} & \textbf{75.7} & \textbf{72.3} & \textbf{72.6} & \textbf{98.4} & \textbf{88.5} & \textbf{96.5} & \textbf{91.9} \\
		\midrule
		RGB-/IR-only$^\dagger$ & -- & 82.3 & 74.3 & -- & -- & 78.3 & 77.2 & -- & -- & 76.1 & 73.2 & -- & -- & 90.6 & 96.9 & -- \\
		\bottomrule
	\end{tabular}
	}
	\caption{Four-benchmark mAP@0.5 under a unified protocol (Comp.: Complete). $^\dagger$RGB-only (M-IR) and IR-only (M-RGB) YOLOv11-L detectors with the same splits and recipe, excluded from bold.}
	\label{tab:main_missing_modality_comparison}
\end{table*}

\noindent\textbf{Datasets and Metrics.}
We evaluate SCAI on M$^3$FD~\cite{Liu_2022_CVPR}, DroneVehicle-OBB~\cite{sun2020drone}, VEDAI~\cite{razakarivony2016vehicle}, and LLVIP~\cite{Jia_2021_ICCV}. Splits are 2{,}940/630/630, 17{,}990/1{,}469/8{,}980, 887/126/255, and 10{,}823/1{,}202/3{,}463. We report mAP@0.5 throughout and mAP@[0.5:0.95] on DroneVehicle-OBB with oriented-box IoU. Following prior work~\cite{qingyun2022cross}, we convert VEDAI OBBs to enclosing horizontal boxes. All methods use horizontal-box IoU on VEDAI. Settings are Complete, Missing-IR (M-IR), Missing-RGB (M-RGB), and Random Missing (RM). RM assigns each test image to M-IR or M-RGB with a fixed, nearly balanced split and computes mAP@0.5 once over merged predictions, thus also reflecting cross-state score comparability.

\noindent\textbf{Training and Evaluation.}
We build SCAI on YOLOv11-L~\cite{yolo11_overview} with $K=96/96/128$ atoms at P3--P5. SCAI and the six YOLO-compatible baselines, re-implemented in YOLOv11-L, are trained for 150 epochs on one NVIDIA RTX A6000 using SGD (learning rate 0.01, cosine decay, batch size 16). DETR-family methods retain their original architectures; DAMSDet uses AdamW (learning rate $10^{-4}$, 3-epoch warm-up, then constant). No baseline is re-tuned. Inputs are $640 \times 640$, except VEDAI at $1024 \times 1024$. All re-implemented methods share splits, resolutions, the 0.8/0.1/0.1 availability sampling, and test assignments. Directional methods keep only their native recovery direction, with zero images otherwise. Results average three seeds, and only $\lambda_{\mathrm{im}}$ is tuned on M$^3$FD validation data.

\subsection{Main Results}

\noindent\textbf{DroneVehicle.}
Table~\ref{tab:dronevehicle} reports published and re-implemented results under the official protocol~\cite{Zhang_2026_CVPR,dang2025ddfd,zhang2024e2e,lou2026infrared,oafa,Zhao_2025_ICCV,guo2024damsdet,gao2026mfhnasa,li2025fd2,aunet}. SCAI is best among multimodal methods in all settings, exceeding DAMSDet by 30.4 points under M-RGB, while directional CMVQ falls to 33.4 under its zero-image M-RGB fallback. One SCAI checkpoint trails the RGB-only detector by 2.1 points and matches the IR-only one. On HBB, it surpasses Scarf-DETR in all settings with less than half the parameters. SCAI uses 46.6M parameters and 156.7 GFLOPs on DroneVehicle-OBB and is the fastest among profiled methods on M$^3$FD, reaching 108.05 FPS in every state (RTX A6000, FP32, batch size 8).

\begin{figure*}[t]
	\centering
	\includegraphics[width=\textwidth]{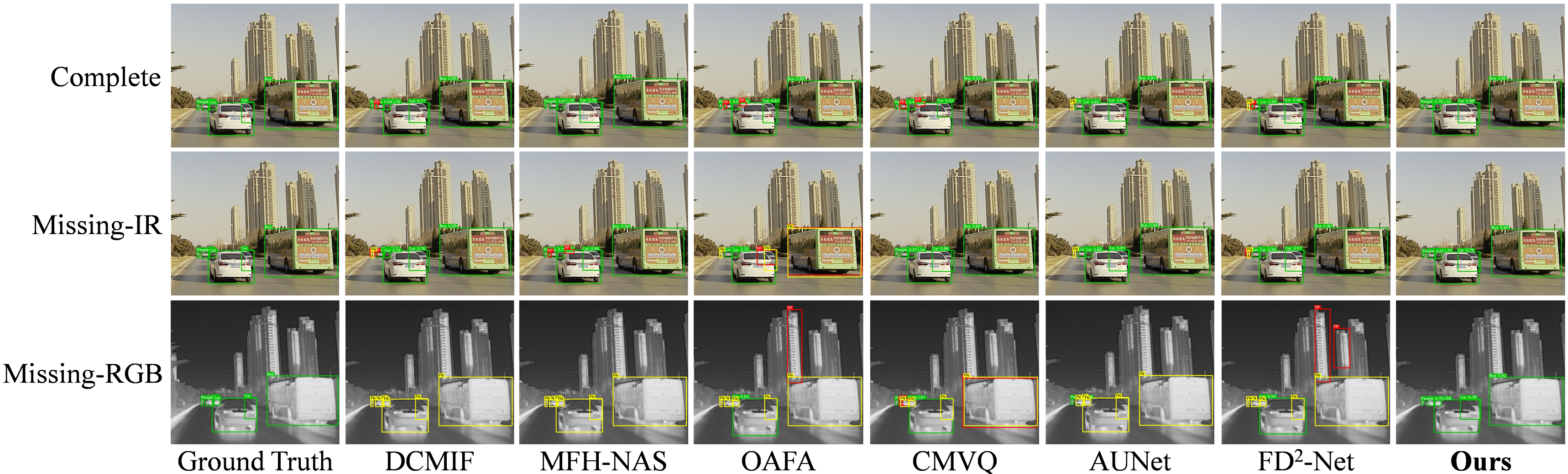}
	\caption{Qualitative comparison on M$^3$FD under Complete, M-IR, and M-RGB settings. Green, red, and yellow boxes denote correct detections, false positives, and missed detections, respectively.}
	\label{fig3}
\end{figure*}

\noindent\textbf{Results across Benchmarks.}
SCAI outperforms the multimodal baselines in Table~\ref{tab:main_missing_modality_comparison} across all settings. Gains peak where competing methods degrade most: 28.4--30.8 points under M-RGB on M$^3$FD, DroneVehicle-OBB, and VEDAI, and 28.1 under M-IR on LLVIP. It trails unimodal detectors by 0.4--3.1 points under M-IR and at most 4.0 under M-RGB, while missing modalities still cost accuracy, notably RGB on VEDAI and M$^3$FD, and IR on LLVIP. In the supplementary comparison, reported Scarf-DETR results exceed SCAI on LLVIP under both missing settings, yet our reproduced Scarf-DETR RM (80.8) is far below its mean per-subset AP (95.5), whereas SCAI's values nearly coincide (91.9 vs.\ 92.0). In Figure~\ref{fig3}, SCAI retains more correct detections than competing methods when either modality is missing.

\subsection{Ablation Study}

\noindent\textbf{Unified Fusion and Bidirectional Imputation.}
Table~\ref{tab:ablation} examines how shared-coordinate fusion and bidirectional imputation support unified missing-modality detection, using channel-wise concatenation as the baseline. When a missing direction lacks a trained imputer, the unavailable modality is replaced by an all-zero image before its backbone, without coefficient substitution or cross-modal copying. Replacing concatenation with SDAF improves M-RGB and RM by 20.8 and 17.6 points, showing the value of shared-coordinate fusion when one stream is absent. The unidirectional CMI variants gain clearly in their trained directions but transfer weakly to the opposite condition, exposing the limits of direction-specific recovery. BiGCMI resolves this imbalance by learning both mappings jointly, improving M-IR and M-RGB by 21.4 and 21.9 points over SDAF and surpassing the unidirectional variants by 12.9 and 16.8 points. Together, shared-coordinate fusion and joint bidirectional imputation make recovery robust and balanced.

\begin{table}[!t]
	\centering
	\setlength{\tabcolsep}{1pt}
		\begin{tabular}{lcccc}
			\toprule
			Variant & Complete & M-IR & M-RGB & RM \\
			\midrule
			Baseline
			& 85.4 & 53.9 & 27.6 & 34.5 \\
			+ SDAF
			& 87.9 & 57.8 & 48.4 & 52.1 \\
			+ SDAF + CMI (RGB$\rightarrow$IR)
			& 88.2 & 66.3 & 50.7 & 56.1 \\
			+ SDAF + CMI (IR$\rightarrow$RGB)
			& 88.1 & 59.7 & 53.5 & 55.1 \\
			\textbf{+ SDAF + BiGCMI (SCAI)}
			& \textbf{88.5} & \textbf{79.2}
			& \textbf{70.3} & \textbf{73.1} \\
			\bottomrule
		\end{tabular}
	\caption{Component ablation on M$^3$FD. Each CMI variant trains only its indicated direction, with other settings fixed.}
	\label{tab:ablation}
\end{table}

\begin{table}[!t]
	\centering
	{\small
	\setlength{\tabcolsep}{3.5pt}%
	\begin{tabular}{@{}lcccc@{}}
		\toprule
		Variant & Complete & M-IR & M-RGB & RM \\
		\midrule
		w/o BiGCMI spatial gate
		& 87.3 & 62.4 & 63.1 & 61.3 \\
		Copied available mass
		& 87.6 & 66.7 & 63.7 & 62.3 \\
		Direct fusion gate & 88.0 & 76.9 & 68.4 & 71.8 \\
		\midrule
		Code--mass pair copy & 85.3 & 76.4 & 67.8 & 70.2 \\
		Observed-side enhancement & 87.1 & 76.3 & 68.1 & 72.1 \\
		\midrule
		\textbf{Full BiGCMI (SCAI)}
		& \textbf{88.5} & \textbf{79.2}
		& \textbf{70.3} & \textbf{73.1} \\
		\bottomrule
	\end{tabular}
	}
	\caption{BiGCMI design and imputation controls on M$^3$FD. All variants share SCAI's backbone, schedule, and state sampling; observed-side enhancement matches its parameters.}
	\label{tab:bigcmi_internal}
\end{table}

\noindent\textbf{BiGCMI Design and Imputation Controls.}
In Table~\ref{tab:bigcmi_internal}, removing the spatial gate or copying mass lowers M-IR/M-RGB by 16.8/7.2 and 12.5/6.6 points, respectively, with Complete nearly unchanged. The gate locates code updates; mass calibration controls imputed contributions and outperforms a parameter-matched direct gate by 2.3/1.9 points. SCAI also surpasses code--mass copying by 2.8/2.5 points and equally sized observed-side enhancement by 2.9/2.2, supporting benefits beyond added capacity. Imputed codes reduce foreground MAE to observed targets by 13.0\%/11.5\% versus source copying (RGB$\to$IR/IR$\to$RGB).

\noindent\textbf{Relation to DCMIF.}
On M$^3$FD Missing-IR, the detector-level DCMIF-style control scores 71.3; adding the code--mass interface/SDAF and then mass calibration yields 76.8 and 77.9. Full SCAI is listed for reference: 79.2, with 18\% fewer parameters than the control.

\noindent\textbf{Representation and Regularization.}
Table~\ref{tab:shared_dictionary_ablation} fixes the backbone, fusion stages, data protocol, and schedule. Dense fusion combines projected latent maps without coefficient--mass pairs, and dense bidirectional imputation (DBI) also imputes the missing dense map in both directions with nearly equal parameters. SCAI exceeds DBI by 7.6/6.0 points under M-IR/M-RGB. Separate dictionaries with matched modules improve Complete over dense fusion but degrade all missing settings. Sharing the dictionary raises M-IR, M-RGB, and RM by 20.1, 23.7, and 20.6 points, mainly reflecting index compatibility, as no atom mapping is used. Removing the dense residual lowers Complete, M-IR, M-RGB, and RM by 1.2, 1.4, 1.1, and 1.8 points, while jointly removing the coordinate regularizers costs 0.7--1.0. Halving or doubling the atom counts, or fixing $\rho$, also lowers accuracy, supporting the default setting (supplementary material).

\begin{table}[!t]
	\centering
	{\small
		\setlength{\tabcolsep}{3pt}%
		\begin{tabular}{@{}lcccc@{}}
			\toprule
			Variant & Complete & M-IR & M-RGB & RM \\
			\midrule
			Common dense fusion & 86.1 & 62.9 & 61.2 & 60.7 \\
			Dense bidir.\ imputation (DBI) & 87.3 & 71.6 & 64.3 & 66.7 \\
			Separate dictionaries   & 87.8 & 59.1 & 46.6 & 52.5 \\
			\midrule
			w/o dense residual & 87.3 & 77.8 & 69.2 & 71.3 \\
			w/o all coord.\ regularizers & 87.8 & 78.4 & 69.3 & 72.3 \\
			\midrule
			\textbf{SCAI (shared dictionary)}
			& \textbf{88.5} & \textbf{79.2} & \textbf{70.3} & \textbf{73.1} \\
			\bottomrule
		\end{tabular}
	}
	\caption{Representation and regularization ablations on M$^3$FD. Separate dictionaries differ from SCAI only in dictionary sharing, with matched BiGCMI and SDAF; the last two variants each remove one component from SCAI.}
	\label{tab:shared_dictionary_ablation}
\end{table}

\begin{figure}[t]
	\centering
	\includegraphics[width=\linewidth]{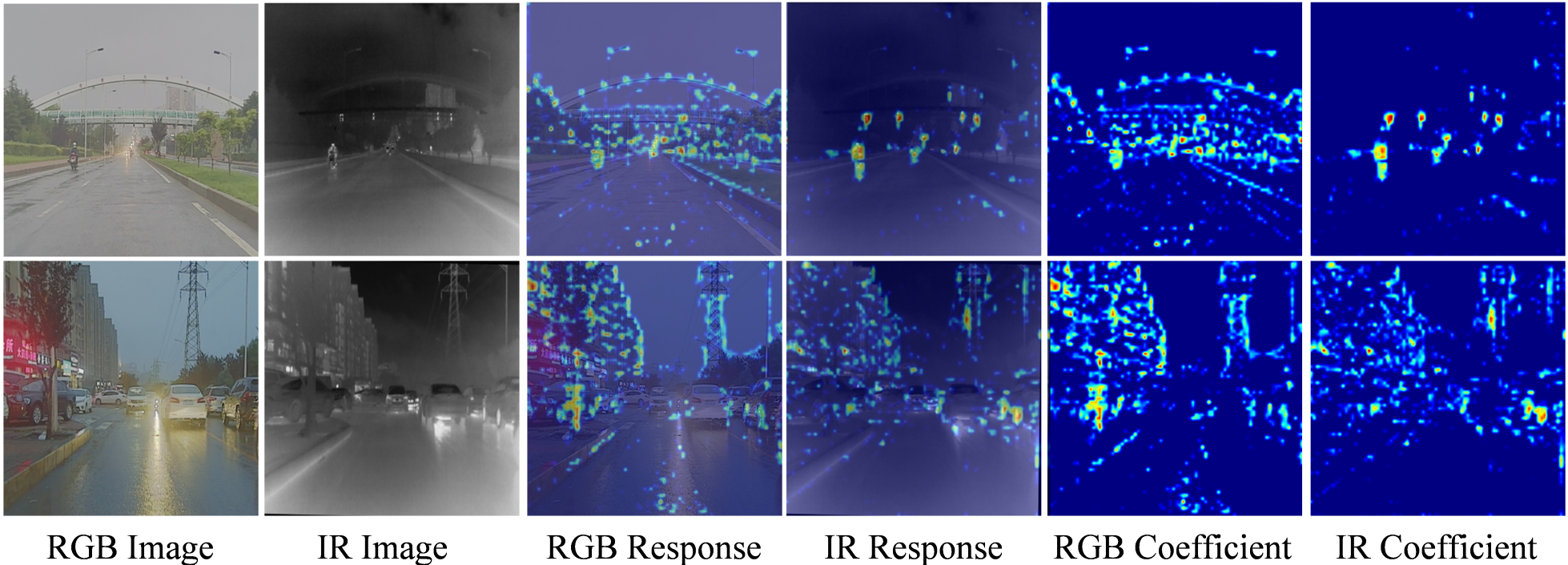}
	\caption{
		Visualization of RGB--IR responses and coefficient activations. Compared with modality responses, coefficient maps show less diffuse background activation and stronger emphasis on salient objects and scene structures.
	}
	\label{fig:coefficient_visualization}
\end{figure}

\subsection{Representation Analysis}

\noindent\textbf{Shared-Index Compatibility.}
Gap-FG and Gap-All measure same-index RGB--IR correlation gains over shuffled atom pairs inside ground-truth boxes and at all locations. FG Energy is the activation share inside boxes. Averaged over 50 shuffles, sharing raises Gap-FG from 0.0322 to 0.0540 and Gap-All from 0.0336 to 0.0691 relative to separate dictionaries, with positive paired gains in every shuffle, and FG Energy from 0.5834 to 0.6597, above the box-area prior. SCAI's Gap-FG stays positive in 96.8--99.5\% of valid images and at four sampled epochs, supporting stability.

\noindent\textbf{Coefficient Visualization.}
In Figure~\ref{fig:coefficient_visualization}, modality responses show diffuse background activation, whereas coefficient maps concentrate on pedestrians, vehicles, and road boundaries and are more similar across RGB and infrared.

\section{Conclusion}

We have presented Sparse-Coordinate Alignment and Imputation (SCAI), a detector-level framework for robust RGB-IR detection under Complete, Missing-IR, and Missing-RGB inputs. SCAI encodes RGB and infrared features as coefficient-mass pairs over a shared dictionary, providing shared atom-indexed coordinates for code imputation and fusion. SDAF fuses and decodes the selected pairs, while BiGCMI predicts the missing coefficient code and calibrates its mass in either direction. Pair substitution routes all three input states through the same detector without image reconstruction or condition-specific models. Nevertheless, SCAI currently relies on spatially registered inputs, and its accuracy still drops when the missing modality carries unique cues, such as infrared in low-light scenes. In future work, we will relax the registration assumption of shared atom indices and further narrow this accuracy gap via cross-modal priors.

\section*{Acknowledgments}
This work is supported by the New Generation Artificial Intelligence-National Science and Technology Major Project (2026ZD0126602), the National Natural Science Foundation of China (62576031), the Bei\kern0pt jing Natural Science Foundation under Grant 4264125, the Fundamental Research Funds for the Central Universities (FRF-IDRY-25-003), and the Guangdong Basic and Applied Basic Research Foundation (No.~2024A1515110065).

\bibliography{aaai2027}

\end{document}


\maketitle
	
	\appendix

\section{Additional Optimization and Implementation Details}
\label{sec:supp_protocol}

This section provides the unified evaluation and training protocol, architecture-preserving comparisons with external detector families, the complete formulations of the sparse-coordinate regularizers, the code--mass parameterization and constraint details, the implementation of sparse encoding, and the hyperparameters used in all experiments.

\subsection{Unified Evaluation Protocol}

\noindent\textbf{Dataset Selection.}
We select M$^3$FD, DroneVehicle-OBB, VEDAI, and LLVIP to evaluate missing-modality robustness across complementary RGB-IR detection settings. M$^3$FD and LLVIP cover ground-level scenes with different illumination and modality dependencies, whereas DroneVehicle-OBB and VEDAI extend the evaluation to aerial vehicle detection with smaller targets and different scene structures. DroneVehicle-OBB further provides oriented-box annotations, while VEDAI enables evaluation under the widely used horizontal-box protocol. Together, these benchmarks span different viewpoints, object categories, annotation formats, and RGB-IR dependencies, allowing us to assess whether SCAI generalizes across datasets rather than benefiting from a single scene type or dominant modality.

\noindent\textbf{VEDAI Box Protocol.}
VEDAI provides oriented bounding-box annotations. Following the prior HBB protocol cited in the main paper, we convert each oriented box to its enclosing horizontal rectangle using the minimum and maximum coordinates of its four vertices. All compared methods, ablations, and input-availability settings use the same converted annotations and horizontal-box IoU.

\noindent\textbf{Computing Environment.} All experiments are conducted on a server running Ubuntu 24.04.3 LTS with an AMD EPYC 7643 processor. Each training or evaluation run uses a single NVIDIA RTX A6000 GPU with 48~GB memory. The implementation uses Python 3.10.16, PyTorch 2.8.0, CUDA 12.8, and cuDNN 9.10.2. Runtime measurements are conducted on the same GPU using FP32 inference.

\noindent\textbf{Re-implemented-Method Protocol.}
The unified comparison uses the same dataset splits, input resolutions, Complete/M-IR/M-RGB sampling probabilities of 0.80/0.10/0.10, and fixed test assignments. Each re-implementation retains its core fusion, recovery, or routing mechanism. YOLO-compatible methods are integrated into YOLOv11-L, whereas DETR-family methods retain their native detector architectures. Methods with an originally defined recovery direction retain only that direction. For any unsupported missing condition, the unavailable input is replaced by a zero image without adding a reverse-recovery or availability-aware module. Each fusion/recovery checkpoint is evaluated under Complete, M-IR, M-RGB, and RM. Dedicated RGB-only and IR-only YOLOv11-L references are trained separately using the same splits and optimization recipe, with their respective modality always available. SCAI and the six YOLO-compatible re-implementations (MFH-NAS, OAFA, AUNet, FD$^2$-Net, DCMIF, and CMVQ) use 150 epochs of SGD with initial learning rate 0.01 and cosine decay. DAMSDet retains its native architecture and uses AdamW at $10^{-4}$ for 150 epochs, with three warm-up epochs followed by a constant base learning rate. The Scarf-DETR recipe is specified below. No baseline-specific retuning is introduced.

The main-paper Baseline, SDAF-only control, and one-way CMI variants also use the $0.8/0.1/0.1$ sampling protocol. In an unsupported recovery direction, zero inputs are used during training and evaluation, preserving each method's native recovery mechanism. Such scores measure the zero-image fallback configuration. A zero image can produce nonzero feature responses after the backbone; feature concatenation retains those responses, so exposure to zero inputs does not make the Baseline equivalent to a dedicated unimodal detector.

\noindent\textbf{Evaluation Metrics and Motivation.}
For M$^3$FD, VEDAI, LLVIP, and DroneVehicle-HBB, AP@0.5 is computed using horizontal-box IoU at a threshold of 0.5. For DroneVehicle-OBB, AP@0.5 uses rotated-box IoU. In both cases, mAP@0.5 averages class-wise AP@0.5 over all object classes. We use mAP@0.5 as the primary metric because it is widely reported in RGB-IR detection and enables consistent comparison across datasets and modality-availability settings. For DroneVehicle-OBB, we additionally report mAP@[0.5:0.95], which averages class-wise AP over rotated-IoU thresholds from 0.50 to 0.95 in increments of 0.05 and provides a stricter assessment of localization quality. Complete, M-IR, and M-RGB evaluate the full test set under a uniform availability condition, whereas RM evaluates the fixed mixed-condition test set defined below.

\noindent\textbf{Random-Missing Protocol.} 
The M-IR and M-RGB settings evaluate the full test set under a uniform missing condition and constitute the primary directional evaluations of missing-modality robustness. RM provides a complementary mixed-availability setting in which the unavailable modality varies across test samples. It assigns each sample to either M-IR or M-RGB using a fixed, approximately balanced partition, with no Complete samples included. The partition is generated once using random seed 2026 and is shared by every compared method and all ablations that report RM.

For each sample, inference is performed under its assigned missing condition. The resulting predictions are merged in the original test-set order, and AP is computed once against the annotations of the complete mixed-condition test set. The RM score is therefore neither an average of the full-test M-IR and M-RGB results nor a weighted average of subset-level AP values.

Using the same sample-level assignment for every method provides a paired comparison under an identical mixed-availability test set and prevents differences between methods from being caused by different missing-state assignments. RM is therefore interpreted as performance on this controlled mixed-condition test set, rather than as a Monte Carlo estimate over all possible missing-pattern realizations. Importantly, the conclusions regarding the two imputation directions are based on the full-test M-IR and M-RGB evaluations and do not depend on the RM partition.

\subsection{Statistical Evaluation Protocol}

The main SCAI results, six YOLO-compatible re-implementations, DAMSDet, and ablations use three independent training runs with seeds 2025, 2026, and 2027. The LLVIP runs, progressive DCMIF-style controls, and fixed-checkpoint bypass evaluation are indexed as runs 0, 1, and 2. Dataset splits and RM assignments remain fixed across repetitions. Tables below report the available mean and standard-deviation summaries. Dictionary-size and fixed-threshold sensitivity results are single-run diagnostics, and code-error diagnostics use a fixed checkpoint. Training-run variability, variation across atom permutations, and changes across test perturbations are reported as distinct quantities.

\begin{table*}[!t]
\centering
\small
\setlength{\tabcolsep}{4pt}
\begin{tabular*}{\linewidth}{@{\extracolsep{\fill}}lcccc@{}}
\toprule
Dataset & \makecell{RGB-only\\AP50/AP50:95} & SCAI M-IR AP50 & \makecell{IR-only\\AP50/AP50:95} & SCAI M-RGB AP50 \\
\midrule
M$^3$FD & 82.26/53.87 & 79.2 & 74.31/52.27 & 70.3 \\
LLVIP & 90.60/51.87 & 88.5 & 96.88/63.62 & 96.5 \\
VEDAI & 76.12/41.77 & 75.7 & 73.21/38.62 & 72.3 \\
DroneVehicle-OBB & 78.30/62.50 & 76.2 & 77.20/59.40 & 77.3 \\
\bottomrule
\end{tabular*}
\caption{Dedicated RGB-only/IR-only YOLOv11-L references under the same dataset splits and training recipe as SCAI. Values are multi-run means. AP50:95 averages AP over IoU thresholds from 0.50 to 0.95; DroneVehicle uses oriented boxes.}
\label{tab:supp_unimodal_references}
\end{table*}

\subsection{Dedicated Unimodal References}
Table~\ref{tab:supp_unimodal_references} compares dedicated RGB-only and IR-only YOLOv11-L detectors with SCAI under the corresponding missing condition. The dedicated detector always receives its training modality; SCAI uses one checkpoint across availability states. The M-IR/M-RGB gaps to these references are 3.1/4.0 AP50 on M$^3$FD, 2.1/0.4 on LLVIP, 0.4/0.9 on VEDAI, and 2.1/$-0.1$ on DroneVehicle-OBB. These results quantify the accuracy tradeoff of unified inference alongside comparisons with retrained fusion/recovery methods.

\subsection{Architecture-Preserving External Baseline}
\label{sec:supp_external_comparisons}

\noindent\textbf{Compared with Scarf-DETR.} We additionally evaluate Scarf-DETR~\cite{yang2026modality} as an architecture-preserving external baseline. Scarf-DETR is a directly relevant availability-aware detector. It equips a DETR variant with a Scarf Neck whose modality-agnostic deformable attention adapts feature processing to either one available modality or a complete RGB--IR pair. Its pseudo-modality-dropout strategy further exposes the detector to complete- and incomplete-modality inputs during training.

SCAI is implemented on YOLOv11-L and inserts shared-coordinate fusion and bidirectional imputation at the P3--P5 feature scales, whereas Scarf-DETR retains its native DETR-family architecture and feature-interaction mechanism. Directly porting Scarf-DETR to YOLOv11-L would alter its query-based detection architecture and modality-agnostic neck. We therefore report Scarf-DETR as an architecture-preserving external comparison. This comparison evaluates the two methods at the system level across heterogeneous detector families and complements the same-backbone component and representation analyses in the main paper.

\noindent\textbf{Method-Specific Training and Common Evaluation.} Our reproduced Scarf-DETR runs and SCAI use the same dataset splits, input resolutions, Complete/M-IR/M-RGB sampling probabilities of 0.8/0.1/0.1, and fixed test assignments. Scarf-DETR retains its native configuration: the RGB and infrared streams use a shared-parameter Swin-L backbone with Objects365+COCO initialization, and the model is trained for 12 epochs with AdamW, an initial learning rate of $1\times10^{-4}$, and standard DETR scale jitter. Preserving this recipe avoids confounding its performance with an optimizer or schedule change and evaluates the method in its intended configuration. SCAI retains the YOLOv11-L architecture and the 150-epoch SGD training protocol described in the main paper.

M$^3$FD, LLVIP, and VEDAI are evaluated under their common horizontal-box protocols. Scarf-DETR does not provide an oriented-box prediction head; its DroneVehicle results therefore use horizontal bounding boxes. To enable a protocol-matched comparison on DroneVehicle, SCAI is separately trained and evaluated using the same HBB annotations, input resolution, availability sampling, and test assignments. The DroneVehicle-HBB comparison also appears as a separately labeled panel in the main paper. Its horizontal-IoU scores remain separate from DroneVehicle-OBB results.

\begin{table}[tbp]
	\centering
	{\small
		\setlength{\tabcolsep}{2.4pt}
		\begin{tabular*}{\linewidth}{@{\extracolsep{\fill}}llcccc@{}}
			\toprule
			Dataset & Method & Complete & M-IR & M-RGB & RM \\
			\midrule
			
			\multirow{2}{*}{M$^3$FD}
			& Scarf-DETR
			& 83.3 & 77.5$^\ddagger$ & 65.2$^\ddagger$ & 71.6 \\
			& \textbf{SCAI}
			& \textbf{88.5} & \textbf{79.2}
			& \textbf{70.3} & \textbf{73.1} \\
			
			\midrule
			\multirow{2}{*}{LLVIP}
			& Scarf-DETR
			& \textbf{98.4}$^\ddagger$ & \textbf{92.6}$^\ddagger$
			& \textbf{98.2}$^\ddagger$ & 80.8 \\
			& \textbf{SCAI}
			& \textbf{98.4} & 88.5
			& 96.5 & \textbf{91.9} \\
			
			\midrule
			\multirow{2}{*}{VEDAI}
			& Scarf-DETR
			& 87.6 & 71.5 & 65.3 & 61.2 \\
			& \textbf{SCAI}
			& \textbf{92.3} & \textbf{75.7}
			& \textbf{72.3} & \textbf{72.6} \\
			
			\midrule
			\multirow{2}{*}{\makecell[l]{DroneVehicle-\\HBB}}
			& Scarf-DETR
			& 80.7 & 73.1 & 72.5 & 69.2 \\
			& \textbf{SCAI}
			& \textbf{84.2} & \textbf{77.5}
			& \textbf{75.3} & \textbf{72.7} \\
			
			\bottomrule
		\end{tabular*}
	}
	\caption{
		Cross-benchmark HBB comparison between Scarf-DETR
		and SCAI. M$^3$FD, LLVIP, and VEDAI use the evaluation
		protocols reported in the main paper. For DroneVehicle,
		SCAI is separately trained and evaluated with horizontal-box
		annotations to match Scarf-DETR. $^\ddagger$Reported in the
		original paper under its own splits and configuration
		(Scarf-Align-DETR with Swin-S and ImageNet-1k initialization;
		LLVIP Complete: COCO-pretrained Swin-L). Other Scarf-DETR
		entries are our reproductions with Swin-L and
		Objects365+COCO initialization.
	}
	\label{tab:supp_scarf_cross_benchmark}
\end{table}

\noindent\textbf{Cross-Benchmark Comparison.}
Table~\ref{tab:supp_scarf_cross_benchmark} compares SCAI with Scarf-DETR under common HBB evaluation protocols across four benchmarks. SCAI leads all four settings on M$^3$FD, VEDAI, and DroneVehicle-HBB. On LLVIP, the originally reported Scarf-DETR results exceed SCAI in the two uniform missing states, whereas on our fixed partition SCAI leads pooled RM. The original paper's mixed settings discard images under its own protocol and splits and are not directly comparable to our fixed RM partition. The RM decomposition below distinguishes per-condition accuracy from cross-state confidence ranking. Architecture and pretraining differences are retained in this system-level comparison, while the matched controls below examine the contributions within SCAI.

\noindent\textbf{DroneVehicle HBB Comparison.}
Table~\ref{tab:supp_scarf_dronevehicle_hbb} presents the protocol-matched HBB comparison on DroneVehicle. Both methods use the same horizontal-box annotations, $640\times640$ inputs, availability-state assignments, and test split. SCAI improves mAP@0.5 over Scarf-DETR by 3.5, 4.4, and 2.8 points under Complete, M-IR, and M-RGB, respectively. It also achieves higher AP@0.5 for every object class across all three input settings. These results show that SCAI outperforms the availability-aware DETR under the matched HBB protocol while using fewer parameters and substantially lower computational cost.

\begin{table*}[tbp]
	\centering
	{\small
		\setlength{\tabcolsep}{8pt}
		\begin{tabular*}{\linewidth}{@{\extracolsep{\fill}}llcccccccc@{}}
			\toprule
			Method & Test Setting
			& Car & Truck & Freight & Bus & Van
			& mAP@0.5 & Params (M) & GFLOPs \\
			\midrule
			\multirow{3}{*}{Scarf-DETR}
			& Complete (RGB+IR)
			& 96.7 & 82.8 & 64.9 & 91.6 & 67.5
			& 80.7 & 95.1 & 503.6 \\
			& Missing-IR
			& 94.5 & 69.1 & 53.6 & 89.8 & 58.1
			& 73.1 & 95.1 & 503.6 \\
			& Missing-RGB
			& 90.7 & 69.8 & 58.5 & 86.8 & 56.7
			& 72.5 & 95.1 & 503.6 \\
			\midrule
			\multirow{3}{*}{\textbf{SCAI}}
			& Complete (RGB+IR)
			& \textbf{98.1} & \textbf{85.2}
			& \textbf{68.8} & \textbf{96.8}
			& \textbf{72.1} & \textbf{84.2}
			& \textbf{45.9} & \textbf{157.8} \\
			& Missing-IR
			& \textbf{95.8} & \textbf{74.7}
			& \textbf{65.9} & \textbf{91.5}
			& \textbf{59.7} & \textbf{77.5}
			& \textbf{45.9} & \textbf{157.8} \\
			& Missing-RGB
			& \textbf{91.5} & \textbf{75.8}
			& \textbf{60.1} & \textbf{90.6}
			& \textbf{58.6} & \textbf{75.3}
			& \textbf{45.9} & \textbf{157.8} \\
			\bottomrule
		\end{tabular*}
	}
	\caption{
		Protocol-matched HBB comparison between Scarf-DETR
		and SCAI on the DroneVehicle test split at
		$640\times640$. Class columns report AP@0.5, and
		mAP@0.5 averages AP@0.5 across the five object classes
		using horizontal-box IoU.
	}
	\label{tab:supp_scarf_dronevehicle_hbb}
\end{table*}

\noindent\textbf{Inference Efficiency.}
Table~\ref{tab:supp_inference_efficiency} reports M$^3$FD inference with $640\times640$ FP32 inputs on one NVIDIA RTX A6000. Baseline timings use Complete inputs. Complete, M-IR, and M-RGB measurements give the same SCAI throughput at the reported precision: 108.05 FPS at batch size 8 and 92.45 FPS at batch size 16. The corresponding 9.3/10.8 ms per image are batch execution times divided by batch size. The profiled implementation executes both streams and directional modules, with availability selecting the representations routed into fusion. These measurements describe system-level throughput and batch-amortized time rather than batch-one request latency.

\begin{table}[tbp]
	\centering
	{\small
	\setlength{\tabcolsep}{5.5pt}
	\begin{tabular*}{\linewidth}{@{\extracolsep{\fill}}lcccc@{}}
		\toprule
		\multirow{2}{*}{Method}
		& \multicolumn{2}{c}{BS = 8}
		& \multicolumn{2}{c}{BS = 16} \\
		\cmidrule(lr){2-3}
		\cmidrule(lr){4-5}
		& FPS $\uparrow$
		& ms/image $\downarrow$
		& FPS $\uparrow$
		& ms/image $\downarrow$ \\
		\midrule
		MFH-NAS    & 92.74 & 10.8 & 77.12 & 13.0 \\
		OAFA       & 93.10 & 10.7 & 79.91 & 12.5 \\
		AUNet      & 105.27 & 9.5 & 91.53 & 10.9 \\
		FD$^2$-Net & 65.50 & 15.3 & 58.98 & 17.0 \\
		Scarf-DETR & 12.16 & 82.2 & 11.89 & 84.1 \\
		DCMIF      & 103.30 & 9.7 & 89.97 & 11.1 \\
		\makecell[l]{SCAI: Complete,\\M-IR, M-RGB} & \textbf{108.05} & \textbf{9.3}
		& \textbf{92.45} & \textbf{10.8} \\
		\bottomrule
	\end{tabular*}
	}
	\caption{
		System-level inference efficiency on M$^3$FD using
		$640\times640$ FP32 inputs on a single NVIDIA RTX A6000 GPU.
		Per-image time is batch-amortized. Baselines use Complete inputs; all three SCAI states share the reported timings.
	}
	\label{tab:supp_inference_efficiency}
\end{table}

\subsection{Optimization and Unified Training}
\label{subsec:supp_unified_training}

\noindent\textbf{Training Objective.}
SCAI is trained end-to-end with detection supervision, sparse-coordinate regularization, and bidirectional coefficient-code imputation. Paired training data provide observed coefficient-code targets for both imputation directions. At fusion scale $\ell$, the bidirectional imputation loss is
\begin{equation}
    \mathcal{L}_{\mathrm{im}}^{\ell}
    =
    \sum_{q\in\mathcal{Q}}
    \operatorname{MAE}\!\left(
        \hat{C}^{q,\ell},
        \operatorname{sg}\!\left(C^{q,\ell}\right)
    \right),
    \qquad
    \mathcal{Q}=\{r,t\},
    \label{eq:supp_imputation_loss}
\end{equation}
where $\operatorname{sg}(\cdot)$ blocks gradients through the observed coefficient-code targets. Both directional imputers are optimized jointly, although their parameters are independent. The coefficient-code branches receive direct supervision from Eq.~\eqref{eq:supp_imputation_loss}. The mass heads are optimized through the detection objective because their role is to regulate the task-level contribution of the imputed representation, rather than to reproduce the observed mass of the hidden modality. The scale-wise regularization term and complete training objective are defined in Eqs.~\eqref{eq:supp_regularization_sum} and~\eqref{eq:supp_total_objective}, respectively.

\noindent\textbf{Unified State Sampling and Inference.}
Each paired sample is assigned to Complete, M-IR, or M-RGB using probabilities $0.80$, $0.10$, and $0.10$, respectively. The same sample-level state is used across all fusion scales. For a simulated missing modality, its observed pair is excluded from SDAF and its dense residual is masked, while BiGCMI supplies the imputed pair. The hidden coefficient code enters only the auxiliary training losses and is never routed into SDAF, the dense residual, or the detection head.

At inference, modality-availability indicators determine deterministic pair substitution before SDAF. Complete, M-IR, and M-RGB inputs are processed by the same checkpoint and the same SDAF and detection pathway. RM introduces no additional model state; it uses the fixed sample-level mixture of M-IR and M-RGB defined above.

The 0.8/0.1/0.1 state distribution is applied uniformly across all benchmarks and re-implemented methods. It keeps Complete inputs as the dominant training state while providing equal exposure to the two missing directions. This choice avoids favoring one imputation direction over the other and preserves the complete-input objective during joint training.

\noindent\textbf{Why Bidirectional Training Helps Supported Directions.}
Both missing-state detection tasks update the shared dictionary, SDAF, and detection head through the detection objective. Paired code targets also supervise the directional predictors and their upstream representations. The code MAE is computed before fusion; its direct supervision is distinct from the detection gradient through SDAF. Joint training can therefore improve the common representation used by an already supported direction. The main one-way-to-bidirectional comparisons yield 12.9/16.8 AP50 gains in the supported M-IR/M-RGB directions.

\subsection{Code--Mass Parameterization and Constraint Details}
\label{subsec:supp_code_mass}

At each spatial location, thresholded dictionary responses form a nonnegative activation vector $A^{q}\geq 0$. Its aggregate dictionary-response mass and normalized atom-composition code are
\begin{equation}
    M^{q}
    =
    \mathbf{1}^{\top}A^{q}\geq 0,
    \qquad
    C^{q}
    =
    \frac{A^{q}}{M^{q}+\epsilon}\geq 0.
    \label{eq:supp_code_mass_parameterization}
\end{equation}
The design separates the atom composition to predict from the strength with which it contributes to detection. The same normalized detector codes serve as paired targets for gated bidirectional prediction and as inputs to fusion before dictionary decoding. Detection supervision learns the missing side's bounded relative mass correction. This extends shared-atom coefficient prediction for fused-image reconstruction in DCMIF~\cite{Zhang_2026_CVPR} into a common detector-level prediction-and-fusion representation. The coefficient--mass pair is a functional parameterization of the thresholded dictionary responses. The normalized code $C^{q}$ specifies the relative atom composition, whereas $M^{q}$ is the aggregate activation used as a task-trained local weighting signal in SDAF. Because matching is performed with normalized projected features and dictionary atoms, $M^{q}$ is not the magnitude of the original detector feature, a reconstruction scale, or a probabilistic confidence estimate. SDAF therefore decodes the fused code without multiplying a fused mass back into the dictionary reconstruction, while the unnormalized detector information remains available through the dense residual path. Under a missing condition, BiGCMI predicts the absent atom composition and applies a bounded, task-driven correction to the available mass before the two modality pairs are weighted in SDAF.

Under a missing-modality condition, the imputed mass remains in the modality softmax even though the corresponding dense residual is masked. The resulting modality weights are neither availability indicators nor probabilistic confidence scores; they jointly regulate the mass-guided coefficient composition and the observed-feature residual. A larger corrected mass places greater emphasis on the imputed code during coefficient composition and correspondingly attenuates the observed-only residual, shifting relative emphasis toward the dictionary branch that contains both observed and imputed coefficient information. Learnable branch scales further balance the dictionary and residual outputs.

For coefficient-code imputation, the proposal is made nonnegative by ReLU, and the final code is normalized over dictionary-atom channels. The direction-specific update coefficient $\eta^{r\rightarrow t}$ or $\eta^{t\rightarrow r}$ globally modulates the proposal update for one mapping direction, whereas the sigmoid spatial gate $G$ provides location-dependent control over where and how strongly the proposal modifies the source code. The update coefficient and spatial gate operate at different levels rather than forming redundant gates. The two directional imputers are structurally identical and jointly trained but use independent parameters.

Given mass-head output $h_{M}$, the implementation uses the positive multiplicative calibration scale
\begin{equation}
    \begin{aligned}
        Q
        &=
        \max\!\left(
            q_{\min},
            1+\gamma\tanh(h_{M})
        \right),\\
        \hat{M}_{\mathrm{miss}}
        &=
        M_{\mathrm{avail}}\odot Q,
    \end{aligned}
    \label{eq:supp_mass_positive_scale}
\end{equation}
where the maximum is applied element-wise. We use $q_{\min}=0.05$ and $\gamma=0.5$. The unconstrained correction therefore lies in $(0.5,1.5)$, so the floor acts only as a numerical positivity safeguard. Here, \emph{calibration} denotes a bounded task-driven correction of the fusion-weighting signal; the mass head is not trained to reproduce a hidden target mass and is not interpreted as probabilistic calibration. The spatial gate is produced by a sigmoid and lies in $(0,1)$, while coefficient proposals, normalized codes, coefficient masses, and imputed masses remain nonnegative.

For M-IR inference, substituting $\hat M^t=M^r\odot Q^{r\rightarrow t}$ into the two-way softmax gives
\begin{equation}
w^t=\sigma\!\left(M^r\odot(Q^{r\rightarrow t}-1)\right).
\label{eq:supp_mass_gate}
\end{equation}
Thus, observed activation mass and its relative correction parameterize a spatial fusion gate trained for detection. Its utility is measured by the direct-gate comparison below; the assigned weight describes learned task contribution rather than a calibrated probability of code accuracy. The dense residual preserves observed features, and the missing residual stays masked. Code--mass decomposition is algebraic, and coordinate regularizers act only during training.

\subsection{Sparse-Coordinate Regularization}

At fusion scale $\ell$, let $\bar{D}^{\ell}\in\mathbb{R}^{K_{\ell}\times d_{\ell}}$ denote the row-normalized shared dictionary, and let $C^{q,\ell}\in\mathbb{R}^{B\times K_{\ell}\times H_{\ell}\times W_{\ell}}$ denote the coefficient-code map of modality $q\in\{r,t\}$. We use four auxiliary regularizers to shape the shared atom-indexed sparse-coordinate space.

\noindent\textbf{Atom Decorrelation.}
To discourage redundant dictionary atoms, we penalize the deviation of the dictionary Gram matrix from the identity matrix:
\begin{equation}
    \mathcal{L}_{\mathrm{cor}}^{\ell}
    =
    \frac{1}{K_{\ell}^{2}}
    \left\|
        \bar{D}^{\ell}
        \bar{D}^{\ell\top}
        -
        I_{K_{\ell}}
    \right\|_{F}^{2}.
    \label{eq:supp_decorrelation}
\end{equation}
This term serves as a soft diversity regularizer rather than imposing an exact orthogonality constraint on the learned atoms.

\noindent\textbf{Normalized-Entropy Sparsity.}
For spatial location $u$ and modality $q$, we define
\begin{equation}
    \pi_{u,k}^{q,\ell}
    =
    \frac{
        C_{u,k}^{q,\ell}
    }{
        \sum_{j=1}^{K_{\ell}} C_{u,j}^{q,\ell} + \epsilon
    },
    \qquad
    \chi_{u}^{q,\ell}
    =
    \mathbf{1}
    \left[
        \sum_{k=1}^{K_{\ell}}C_{u,k}^{q,\ell}>\epsilon
    \right],
    \label{eq:supp_coeff_prob}
\end{equation}
where $\chi_{u}^{q,\ell}$ excludes zero coefficient-code vectors. The normalized coefficient entropy is
\begin{equation}
    \mathcal{H}_{u}^{q,\ell}
    =
    -
    \frac{1}{\log K_{\ell}}
    \sum_{k=1}^{K_{\ell}}
    \pi_{u,k}^{q,\ell}
    \log\left(\pi_{u,k}^{q,\ell}+\epsilon\right).
    \label{eq:supp_coeff_entropy}
\end{equation}
The sparsity regularizer averages this entropy over valid locations and both modalities:
\begin{equation}
    \mathcal{L}_{\mathrm{sp}}^{\ell}
    =
    \frac{1}{2}
    \sum_{q\in\{r,t\}}
    \frac{
        \sum_{u}
        \chi_{u}^{q,\ell}
        \mathcal{H}_{u}^{q,\ell}
    }{
        \sum_{u}\chi_{u}^{q,\ell}+\epsilon
    }.
    \label{eq:supp_sparsity}
\end{equation}
Minimizing Eq.~\eqref{eq:supp_sparsity} encourages each spatial coefficient-code vector to concentrate its response on a small subset of dictionary atoms.

\noindent\textbf{Coefficient Consistency.}
The observed RGB and infrared coefficient-code maps are aligned using a Smooth $\ell_{1}$ objective:
\begin{equation}
    \mathcal{L}_{\mathrm{con}}^{\ell}
    =
    \frac{1}{
        B K_{\ell} H_{\ell} W_{\ell}
    }
    \sum_{b,u,k}
    \phi\left(
        C_{b,u,k}^{r,\ell}
        -
        C_{b,u,k}^{t,\ell}
    \right),
    \label{eq:supp_consistency}
\end{equation}
where
\begin{equation}
    \phi(x)
    =
    \begin{cases}
        \frac{1}{2}x^{2}, & |x|<1,\\
        |x|-\frac{1}{2}, & \text{otherwise}.
    \end{cases}
    \label{eq:supp_smooth_l1}
\end{equation}

\noindent\textbf{Foreground-Guided Alignment.}
We project the ground-truth boxes onto the spatial resolution of scale $\ell$ and construct a binary foreground mask $Y^{\ell}\in\{0,1\}^{B\times 1\times H_{\ell}\times W_{\ell}}$. For each spatial location, the atom-averaged coefficient discrepancy is
\begin{equation}
    \Delta_{b,u}^{\ell}
    =
    \frac{1}{K_{\ell}}
    \sum_{k=1}^{K_{\ell}}
    \phi\left(
        C_{b,u,k}^{r,\ell}
        -
        C_{b,u,k}^{t,\ell}
    \right).
    \label{eq:supp_spatial_discrepancy}
\end{equation}
Foreground-guided alignment is defined as
\begin{align}
    \mathcal{L}_{\mathrm{fg}}^{\ell}
    &=
    \frac{
        \sum_{b,u}
        Y_{b,u}^{\ell}\Delta_{b,u}^{\ell}
    }{
        \sum_{b,u}Y_{b,u}^{\ell}+\epsilon
    }
    \nonumber\\
    &\quad+
    \omega_{\mathrm{bg}}
    \frac{
        \sum_{b,u}
        \left(1-Y_{b,u}^{\ell}\right)
        \Delta_{b,u}^{\ell}
    }{
        \sum_{b,u}
        \left(1-Y_{b,u}^{\ell}\right)+\epsilon
    }.
    \label{eq:supp_foreground}
\end{align}
The background term is assigned a small weight $\omega_{\mathrm{bg}}=0.02$, allowing the regularizer to focus primarily on object regions. When no valid foreground box is present in the batch at a given scale, the foreground-guided term is set to zero.

The scale-wise sparse-coordinate regularization term is
\begin{align}
    \mathcal{L}_{\mathrm{reg}}^{\ell}
    &=
    \lambda_{\mathrm{cor}}
    \mathcal{L}_{\mathrm{cor}}^{\ell}
    +
    \lambda_{\mathrm{sp}}
    \mathcal{L}_{\mathrm{sp}}^{\ell}
    +
    \lambda_{\mathrm{con}}
    \mathcal{L}_{\mathrm{con}}^{\ell}
    \nonumber\\
    &\quad+
    \lambda_{\mathrm{fg}}
    \mathcal{L}_{\mathrm{fg}}^{\ell}.
    \label{eq:supp_regularization_sum}
\end{align}
Let $\mathcal{S}=\{\mathrm{P3},\mathrm{P4},\mathrm{P5}\}$ denote the multi-scale fusion stages. The complete objective combines detection supervision, sparse-coordinate regularization, and bidirectional coefficient-code imputation:
\begin{equation}
    \mathcal{L}
    =
    \mathcal{L}_{\mathrm{det}}
    +
    \sum_{\ell\in\mathcal{S}}
    \left(
        \mathcal{L}_{\mathrm{reg}}^{\ell}
        +
        \lambda_{\mathrm{im}}
        \mathcal{L}_{\mathrm{im}}^{\ell}
    \right).
    \label{eq:supp_total_objective}
\end{equation}
Here, $\mathcal{L}_{\mathrm{det}}$ is the detection objective inherited from the base detector. The coordinate regularizers and bidirectional imputation supervision are optimized jointly with detection rather than as a separate pretraining stage. Because every training sample is a registered RGB--IR pair, $\mathcal{L}_{\mathrm{im}}$ and the coordinate regularizers are computed on the observed codes of both modalities for every sample, independent of the sampled availability state. The sampled state only determines which pairs and residuals enter SDAF; these training losses shape the encoder, dictionary, and imputers but never route a hidden code into the fusion or detection path.

\subsection{Sparse-Encoding Boundary Handling}
\label{subsec:supp_sparse_fallback}

The main paper defines the thresholded activation at spatial location $u$ as
\begin{equation}
    a_{u,k}^{q,\ell}
    =
    \left[
        \frac{s_{u,k}^{q,\ell}}{\tau_{\ell}}
        -
        \rho_{\ell}
    \right]_{+}.
    \label{eq:supp_threshold_activation}
\end{equation}
During early optimization, all thresholded activations at a nonzero feature location can occasionally become zero. To prevent such locations from producing dead coefficient vectors, we use a top-$K_{\min}$ fallback.

Let
\begin{equation}
    r_{u,k}^{q,\ell}
    =
    \frac{s_{u,k}^{q,\ell}}{\tau_{\ell}},
    \qquad
    m_{u}^{q,\ell}
    =
    \sum_{k=1}^{K_{\ell}}
    a_{u,k}^{q,\ell},
    \label{eq:supp_fallback_score}
\end{equation}
and let $\mathcal{T}_{u}^{q,\ell}$ contain the indices of the $K_{\min}$ largest entries of $r_{u}^{q,\ell}$. If $m_{u}^{q,\ell}\leq\epsilon$ while the projected feature is nonzero, we replace the empty activation vector with
\begin{equation}
    \widetilde{a}_{u,k}^{q,\ell}
    =
    \begin{cases}
        \displaystyle
        \frac{
            \exp\left(r_{u,k}^{q,\ell}\right)
        }{
            \sum_{j\in\mathcal{T}_{u}^{q,\ell}}
            \exp\left(r_{u,j}^{q,\ell}\right)
        },
        &
        k\in\mathcal{T}_{u}^{q,\ell},
        \\[10pt]
        0,
        &
        k\notin\mathcal{T}_{u}^{q,\ell}.
    \end{cases}
    \label{eq:supp_topk_fallback}
\end{equation}
We set $K_{\min}=2$. The fallback is applied only when the thresholded support is empty and the projected feature contains a nonzero signal. It is not applied to an explicitly missing or zero-valued feature. This operation is an optimization safeguard and does not replace the threshold-based sparse encoding used at ordinary locations.

The positive temperature and threshold are parameterized as
\begin{equation}
    \tau_{\ell}
    =
    \operatorname{clip}
    \left(
        \exp(\theta_{\tau}^{\ell}),
        0.02,
        2.0
    \right),
    \qquad
    \rho_{\ell}
    =
    \operatorname{softplus}
    \left(\theta_{\rho}^{\ell}\right).
    \label{eq:supp_positive_parameters}
\end{equation}
They are initialized to $\tau_{\ell}=0.20$ and $\rho_{\ell}=0.05$, respectively, and are optimized jointly with the detector.

\subsection{Sparse Activation Statistics}
\label{subsec:supp_sparse_statistics}

We measure the support size of the coefficient-code maps supplied to SDAF. For M-IR and M-RGB, the support statistics include both the observed code and the BiGCMI-imputed code entering the fusion operator. The fallback rate is computed only for observed, nonzero projected-feature locations processed by the sparse encoder; BiGCMI-imputed codes do not invoke the encoder fallback.

\begin{table}[tbp]
    \centering
    {\small
    \setlength{\tabcolsep}{3.0pt}
    \begin{tabular*}{\linewidth}{@{\extracolsep{\fill}}llrrrr@{}}
        \toprule
        Setting & Scale & $K$ & Avg. Active & Active (\%) & Fallback (\%) \\
        \midrule
        \multirow{3}{*}{Complete}
        & P3 & 96  & 8.358 & 8.71 & 0.00 \\
        & P4 & 96  & 3.311 & 3.45 & 0.00 \\
        & P5 & 128 & 1.035 & 0.81 & 0.00 \\
        \midrule
        \multirow{3}{*}{M-IR}
        & P3 & 96  & 5.435 & 5.66 & 0.00 \\
        & P4 & 96  & 2.187 & 2.28 & 0.00 \\
        & P5 & 128 & 1.023 & 0.80 & 0.00 \\
        \midrule
        \multirow{3}{*}{M-RGB}
        & P3 & 96  & 5.449 & 5.68 & 0.00 \\
        & P4 & 96  & 2.209 & 2.30 & 0.00 \\
        & P5 & 128 & 1.046 & 0.82 & 0.00 \\
        \bottomrule
    \end{tabular*}
    }
    \caption{Sparse activation statistics on M$^3$FD. Avg. Active is the mean number of nonzero atom coefficients per valid spatial vector, Active is its ratio to the dictionary size, and Fallback is computed over observed nonzero projected-feature locations.}
    \label{tab:supp_sparse_statistics}
\end{table}

Table~\ref{tab:supp_sparse_statistics} shows active ratios between 0.80\% and 8.71\% across all settings. The M-IR and M-RGB statistics are nearly identical at every scale, and the deeper fusion stages use progressively fewer active atoms. The fallback is not triggered in the recorded evaluation, indicating that the reported inference results do not rely on this safeguard. These measurements establish the realized operating regime of the encoder: the coefficient maps supplied to SDAF retain low-support atom compositions under both complete- and missing-modality inference.

\subsection{Architecture and Hyperparameters}
\label{subsec:supp_hyperparameters}

SCAI is inserted at the P3, P4, and P5 intermediate fusion stages. Each scale uses an independently learned dictionary that is shared between the RGB and infrared streams at that scale. During training, a detector-level pre-forward hook samples one modality-availability state per sample and injects the same missing masks into all P3, P4, and P5 BiGCMI blocks. This realizes sample-level state sharing across scales. For a simulated missing modality, the hook masks its residual feature before SDAF and exposes its observed coefficient code only to the auxiliary training losses, preventing information leakage into the fusion and detection path.

The projected feature dimension is set to half the incoming channel dimension and rounded upward to the nearest multiple of eight:
\begin{equation}
    d_{\ell}
    =
    8
    \left\lceil
        \frac{
            \max\left(16,\,0.5C_{\ell}\right)
        }{8}
    \right\rceil.
    \label{eq:supp_atom_dimension}
\end{equation}
For the YOLOv11-L configuration used in our experiments, this yields $d_{\ell}=256$ at the three fusion scales.

Convolutional projection and hidden blocks use Group Normalization followed by SiLU. The decoded-feature and final output normalization layers use Group Normalization without an additional activation. The number of groups is selected as the largest valid divisor of the channel dimension among $32$, $16$, $8$, $4$, $2$, and $1$. Dictionary atoms are initialized with Kaiming-uniform initialization and normalized along the atom dimension during coefficient encoding and decoding.

\noindent\textbf{Implementation Hyperparameters.}
Unless otherwise specified, SCAI uses
$\lambda_{\mathrm{cor}}=0.01$,
$\lambda_{\mathrm{sp}}=0.005$,
$\lambda_{\mathrm{con}}=0.05$,
$\lambda_{\mathrm{fg}}=0.10$, and
$\lambda_{\mathrm{im}}=0.10$.
The Complete, M-IR, and M-RGB states are sampled with probabilities
$0.80$, $0.10$, and $0.10$, respectively.
The direction-specific update coefficients $\eta^{r\rightarrow t}$ and $\eta^{t\rightarrow r}$ are initialized to 0.1 and globally modulate the proposal updates of their respective mappings.
Given spatial-gate logits $g$, the location-dependent gate is computed as $G=\operatorname{sigmoid}(g/T_g)$ with $T_g=1.0$.
We set the coefficient-mass calibration range to $\gamma=0.5$ and the numerical positivity floor to $q_{\min}=0.05$; the resulting unconstrained multiplicative correction lies in $(0.5,1.5)$.
Training uses SGD with an initial learning rate of $0.01$, momentum $0.937$, and weight decay $5\times10^{-4}$.

\noindent\textbf{Parameter Selection.}
The regularizer weights, atom counts, $\gamma=0.5$, background weight $\omega_{\rm bg}=0.02$, and state probabilities are inherited fixed settings and were not selected using test results. The imputation weight $\lambda_{\rm im}=0.1$ was selected on M$^3$FD validation from $0,0.05,0.1,0.2$ and then retained without retuning. The sensitivity measurements below evaluate these choices while retaining that selection protocol.

\section{Additional Ablation Studies}

All supplementary ablations are conducted on M$^3$FD, report mAP@0.5, and use the same Complete, M-IR, M-RGB, and fixed-RM evaluation protocol as the main paper.

The ablations distinguish modifications to the principal bidirectional imputation pathway from auxiliary refinements of the shared coordinate space. Removing BiGCMI, its spatial gate, the bounded mass correction, or direct coefficient-code supervision produces substantial degradation under missing inputs. These changes provide the primary evidence for their functional roles within the unified imputation-and-fusion pathway. The mass ablation evaluates the usefulness of the task-driven fusion-weighting correction and does not assign a probabilistic or semantic quality interpretation to the aggregate mass. The individual coordinate regularizers produce smaller changes because they jointly shape the representation during end-to-end optimization and are not intended as independent detection modules.

\subsection{Representation-Construction Comparisons}

The variants in Table~5 of the main paper share the same detector backbone, P3--P5 fusion locations, training-state sampling, and optimization protocol.

The dense common-space variant independently maps each modality through a $1\times1$ Conv--Norm--SiLU projection. A learned sigmoid gate predicted from the concatenated latent maps directly fuses the two dense representations, followed by an output projection and a raw-feature residual path. It provides a system-level reference for replacing direct dense fusion with the complete coefficient-space fusion-and-imputation pathway.

The separate- and shared-dictionary variants use the same projected dimensions, atom counts, coefficient normalization, BiGCMI architecture, SDAF modules, and training configuration. They differ only in whether the RGB and infrared streams use independent dictionaries or one shared dictionary. With separate dictionaries, equal channel indices are not constrained to denote the same atom. The variant therefore removes explicit atom-index compatibility while preserving the direct coefficient-level imputation and fusion operations. The shared variant restores this compatibility by making each index refer to the same learned atom in both streams.

The two comparisons answer complementary questions. The dense reference measures the overall change from direct dense fusion to the complete coefficient-space pathway. The separate-versus-shared comparison evaluates the consequence of removing explicit index compatibility while retaining BiGCMI and SDAF, both of which operate directly on equal-index coefficient channels. It is therefore a controlled comparison within the proposed direct coefficient-level pathway rather than a comparison against an independently learned dictionary pair equipped with an additional cross-dictionary transport operator. Relative to separate dictionaries, the shared dictionary improves M-IR, M-RGB, and RM by 20.1, 23.7, and 20.6 points, while improving Complete performance by 0.7 points. The substantially larger missing-input gains support explicit atom-index compatibility as an important basis for the proposed imputation and fusion operations.

\subsection{Dense Bidirectional Imputation Comparison}
\label{subsec:supp_dbi_comparison}

\noindent\textbf{DBI Architecture and Training.} DBI is a backbone-, placement-, and protocol-matched dense control rather than an exact parameter-matched replacement of SCAI. At each P3--P5 fusion stage, the RGB and infrared features are independently projected through a $1\times1$ Conv--GN--SiLU block into dense latent maps. The latent width is 96 at P3 and P4 and 128 at P5. DBI uses two independent directional imputers for RGB$\rightarrow$IR and IR$\rightarrow$RGB, without parameter sharing. Each imputer comprises a $1\times1$ projection, a depthwise $3\times3$ block, a $1\times1$ update head, and an independent spatial gate:

\begin{equation}
	\widehat{z}
	=
	(1-g)\odot z
	+
	g\odot\bigl(z+\alpha U(z)\bigr).
\end{equation}

For valid paired targets, DBI applies bidirectional stop-gradient latent supervision:

\begin{equation}
	\mathcal{L}_{\mathrm{DBI}}
	=
	0.1
	\sum_{q\in\{r,t\}}
	\operatorname{MAE}
	\left(
	\widehat{z}^{q},
	\operatorname{sg}(z^{q})
	\right).
\end{equation}

The selected observed or imputed latent maps are fused by a single $1\times1$ sigmoid gate:

\begin{equation}
	z_f
	=
	g_f\odot z_{\mathrm{in}}^{r}
	+
	(1-g_f)\odot z_{\mathrm{in}}^{t}.
\end{equation}

The residual path uses a fixed average of the two modality branches, with the residual of a missing branch set to zero. Unlike SCAI, DBI does not use dictionary atoms, coefficient--mass parameterization, mass-guided residual weighting, normalized nonnegative codes, or dictionary-specific regularizers.

DBI shares SCAI's YOLOv11-L backbone, P3--P5 insertion locations, detection head, and sample-level Complete/M-IR/M-RGB sampling probabilities of $0.8/0.1/0.1$. Full SCAI and DBI contain 45.835M and 45.013M total parameters, respectively, corresponding to a 1.79\% difference in total model size. Their P3--P5 fusion modules contain 1.470M and 0.647M parameters, respectively. DBI is therefore closely matched in total model capacity but has a smaller fusion module.

\begin{table}[tbp]
	\centering
	\small
	\setlength{\tabcolsep}{2.4pt}
	\renewcommand{\arraystretch}{1.02}
	\begin{tabular*}{\linewidth}{@{\extracolsep{\fill}}lcccc@{}}
		\toprule
		Variant & Complete & M-IR & M-RGB & RM \\
		\midrule
		SDAF (no imputation)
		& 87.9 & 57.8 & 48.4 & 52.1 \\
		DBI
		& 87.3 & 71.6 & 64.3 & 66.7 \\
		SCAI w/o coord. regularizers
		& 87.8 & 78.4 & 69.3 & 72.3 \\
		Full SCAI
		& \textbf{88.5} & \textbf{79.2}
		& \textbf{70.3} & \textbf{73.1} \\
		\bottomrule
	\end{tabular*}
	\caption{Comparison with Dense Bidirectional Imputation (DBI) on M$^3$FD. DBI matches the backbone, P3--P5 insertion locations, detection head, optimizer, training schedule, and availability-state sampling protocol, while operating directly on dense latent features. The regularizer-free SCAI variant retains the shared dictionary, coefficient--mass representation, SDAF, BiGCMI, imputation supervision, and dense residual.}
	\label{tab:supp_dbi_comparison}
\end{table}

As shown in Table~\ref{tab:supp_dbi_comparison}, DBI improves M-IR, M-RGB, and RM over SDAF without imputation by 13.8, 15.9, and 14.6 points, respectively, confirming the value of bidirectional recovery itself. Without coordinate regularization, SCAI further exceeds DBI by 6.8, 5.0, and 5.6 points under the three missing-input settings. Full SCAI provides additional gains of 0.8, 1.0, and 0.8 points, respectively. These results suggest that the shared coefficient--mass coordinate pathway contributes beyond dense bidirectional recovery, while the coordinate regularizers provide smaller complementary improvements.

\subsection{Dense Residual and Coordinate Regularization}

Table~\ref{tab:supp_residual_regularizer_ablation} evaluates the dense residual path and the auxiliary objectives used to structure the shared sparse-coordinate space. All variants retain the same backbone, shared dictionary, SDAF, BiGCMI, imputation supervision, and training protocol.

Removing the dense residual reduces Complete, M-IR, M-RGB, and RM by 1.2, 1.4, 1.1, and 1.8 points, respectively. This result suggests that the observed dense features retain complementary information beyond the normalized dictionary representation and benefit both complete- and missing-modality inference.

Removing atom decorrelation reduces the four metrics by 0.8, 0.4, 1.4, and 1.3 points, with comparatively larger changes under M-RGB and RM. Removing coefficient consistency, foreground-guided alignment, or normalized-entropy sparsity produces smaller changes of 0.3--1.1 points across the four settings. Jointly removing all four coordinate regularizers decreases Complete, M-IR, M-RGB, and RM by 0.7, 0.8, 1.0, and 0.8 points, respectively.

Because these auxiliary objectives are optimized jointly with the detection and imputation losses, their individual effects are not expected to be additive and should be interpreted as comparisons between complete training configurations. Taken together, the individual- and joint-removal variants suggest that the regularizers provide complementary supervision for structuring the shared coordinate space.

\begin{table*}[!t]
\centering
\small
\setlength{\tabcolsep}{4pt}
\begin{tabular*}{\linewidth}{@{\extracolsep{\fill}}lcccc@{}}
\toprule
Variant & Complete & M-IR & M-RGB & RM \\
\midrule
w/o dense residual & $87.3\pm0.272$ & $77.8\pm0.218$ & $69.2\pm0.247$ & $71.3\pm0.231$ \\
w/o atom decorrelation & $87.7\pm0.215$ & $78.8\pm0.195$ & $68.9\pm0.268$ & $71.8\pm0.243$ \\
w/o coefficient consistency & $87.9\pm0.255$ & $78.2\pm0.271$ & $69.5\pm0.286$ & $72.7\pm0.267$ \\
w/o foreground-guided alignment & $88.0\pm0.301$ & $78.1\pm0.256$ & $69.8\pm0.231$ & $72.8\pm0.247$ \\
w/o entropy sparsity & $87.7\pm0.225$ & $78.6\pm0.265$ & $69.5\pm0.214$ & $72.6\pm0.255$ \\
w/o all coordinate regularizers & $87.8\pm0.289$ & $78.4\pm0.271$ & $69.3\pm0.288$ & $72.3\pm0.269$ \\
Full SCAI & $88.5\pm0.298$ & $79.2\pm0.205$ & $70.3\pm0.218$ & $73.1\pm0.309$ \\
\bottomrule
\end{tabular*}
\caption{M$^3$FD AP50, mean$\pm$SD over three independent training runs under the common training-state protocol. SDs are in AP percentage points.}
\label{tab:supp_residual_regularizer_ablation}
\end{table*}

\subsection{BiGCMI Internal Design}

Table~\ref{tab:supp_bigcmi_internal_ablation} evaluates the BiGCMI spatial gate and bounded mass correction. Removing the spatial gate reduces M-IR, M-RGB, and RM by 16.8, 7.2, and 11.8 points, respectively, supporting the importance of location-dependent coefficient updates for missing-modality recovery. For the mass ablation, the missing-modality mass is copied from the available modality instead of receiving the learned bounded correction. This change reduces Complete performance by only 0.9 points, but lowers M-IR, M-RGB, and RM by 12.5, 6.6, and 10.8 points, respectively. The larger degradation under missing inputs supports the bounded correction's role in regulating the imputed pair's contribution through the task-trained SDAF weights. This experiment evaluates a fusion-weighting mechanism; it does not require the aggregate mass to represent probabilistic confidence or to reproduce the hidden modality's observed mass. Removing both the spatial gate and mass correction remains substantially below the full model. The effects are non-additive because the two components jointly determine the imputed coefficient--mass pair.

\begin{table*}[!t]
\centering
\small
\setlength{\tabcolsep}{4pt}
\begin{tabular*}{\linewidth}{@{\extracolsep{\fill}}lcccc@{}}
\toprule
Variant & Complete & M-IR & M-RGB & RM \\
\midrule
w/o BiGCMI spatial gate & $87.3\pm0.218$ & $62.4\pm0.261$ & $63.1\pm0.246$ & $61.3\pm0.232$ \\
Copied available mass (w/o calibration) & $87.6\pm0.209$ & $66.7\pm0.227$ & $63.7\pm0.197$ & $62.3\pm0.209$ \\
w/o gate and calibration & $86.9\pm0.312$ & $64.6\pm0.297$ & $63.5\pm0.265$ & $62.5\pm0.273$ \\
Full BiGCMI (SCAI) & $88.5\pm0.298$ & $79.2\pm0.205$ & $70.3\pm0.218$ & $73.1\pm0.309$ \\
\bottomrule
\end{tabular*}
\caption{M$^3$FD AP50, mean$\pm$SD over three independent training runs under the common training-state protocol. SDs are in AP percentage points.}
\label{tab:supp_bigcmi_internal_ablation}
\end{table*}

\begin{figure*}[t]
	\centering
	\includegraphics[width=0.98\textwidth]{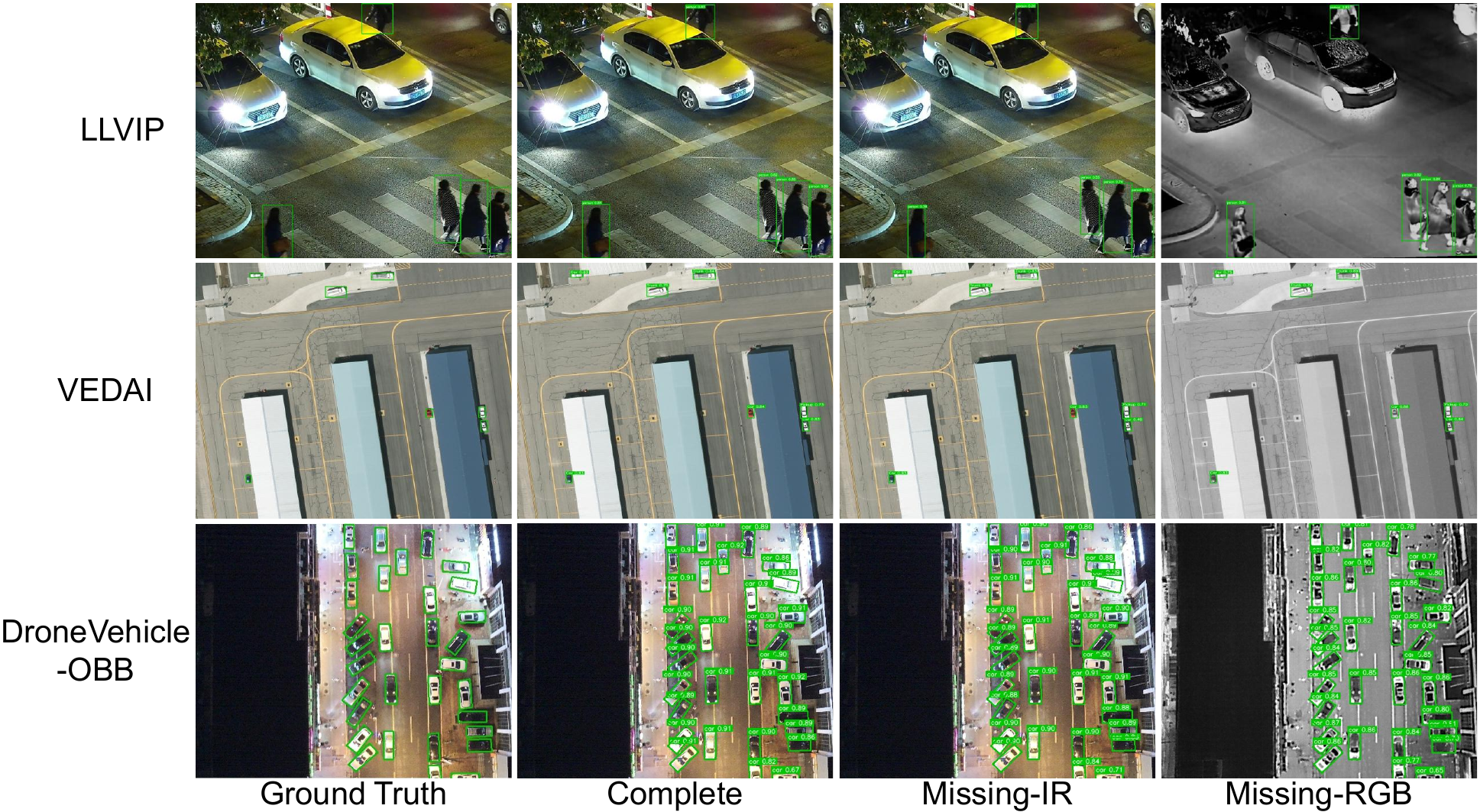}
	\caption{Additional qualitative results of SCAI on LLVIP, VEDAI, and DroneVehicle-OBB. Columns show ground truth and predictions under Complete, M-IR, and M-RGB settings.}
	\label{fig:supp_additional_qualitative}
\end{figure*}

\begin{figure*}[t]
	\centering
	\includegraphics[width=0.98\textwidth]{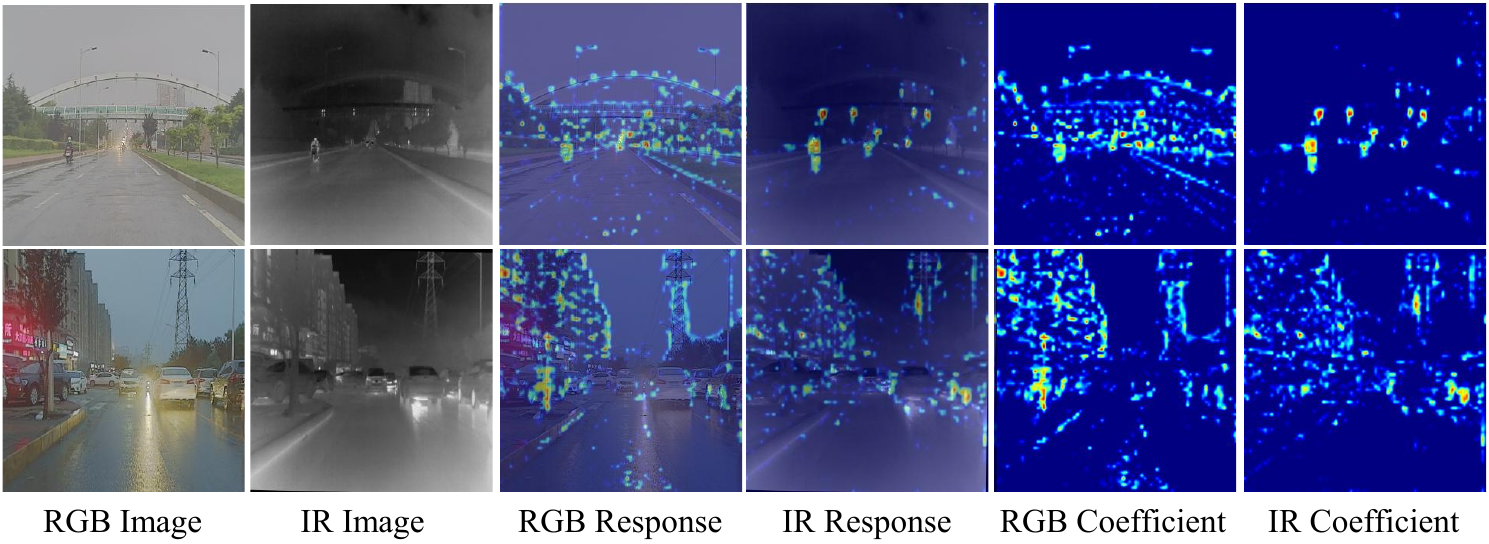}
	\caption{Visualization of modality responses and coefficient activations. Columns show the RGB image, infrared image, RGB response, infrared response, RGB coefficient activation, and infrared coefficient activation. The coefficient maps exhibit less diffuse background activation and greater concentration on salient objects and scene structures.}
	\label{fig:coefficient_visualization}
\end{figure*}

\subsection{Imputation Loss Weight}

Table~\ref{tab:supp_imputation_loss_ablation} studies the imputation-loss weight $\lambda_{\mathrm{im}}$. We compare four candidate weights, $0$, $0.05$, $0.10$, and $0.20$, on the M$^3$FD validation split using the same Complete, M-IR, M-RGB, and fixed-RM protocol as the main evaluation. The setting with the strongest overall validation performance across the four conditions, $\lambda_{\mathrm{im}}=0.10$, is selected before final test evaluation and then fixed for all main experiments and supplementary ablations. Table~\ref{tab:supp_imputation_loss_ablation} reports the corresponding test-set results. Removing $\mathcal{L}_{\mathrm{im}}$ eliminates direct supervision on the imputed coefficient-code maps and reduces M-IR, M-RGB, and RM by 11.1, 7.1, and 11.2 points, respectively, relative to the selected setting. Both $\lambda_{\mathrm{im}}=0.05$ and $\lambda_{\mathrm{im}}=0.20$ also underperform $\lambda_{\mathrm{im}}=0.10$ under the two individual missing directions and RM, supporting the selected intermediate weight.

\begin{table}[tbp]
	\centering
	{\small
	\setlength{\tabcolsep}{6.0pt}
	\begin{tabular*}{\linewidth}{@{\extracolsep{\fill}}lcccc@{}}
		\toprule
		Variant & Complete & M-IR & M-RGB & RM \\
		\midrule
		w/o $\mathcal{L}_{\mathrm{im}}$
		& 87.4 & 68.1 & 63.2 & 61.9 \\
		$\lambda_{\mathrm{im}}=0.05$
		& 87.8 & 72.5 & 65.7 & 67.4 \\
		$\lambda_{\mathrm{im}}=0.10$
		& \textbf{88.5} & \textbf{79.2}
		& \textbf{70.3} & \textbf{73.1} \\
		$\lambda_{\mathrm{im}}=0.20$
		& 88.1 & 75.9 & 67.3 & 70.8 \\
		\bottomrule
	\end{tabular*}
	}
	\caption{Ablation of the imputation-loss weight on M$^3$FD.}
	\label{tab:supp_imputation_loss_ablation}
\end{table}

\section{Shared-Index Compatibility Analysis}
\subsection{Quantitative Index-Compatibility Diagnostics}

We evaluate whether cross-modal coefficient correspondence is directly accessible at the identical atom indices used by BiGCMI and SDAF. For a spatial region $\Omega$, the same-index correlation is computed between RGB and infrared coefficient channels with identical indices
\begin{equation}
    \rho_{\mathrm{same}}(\Omega)
    =
    \frac{1}{K}
    \sum_{k=1}^{K}
    \operatorname{Corr}
    \left(
    C^{r}_{k,\Omega},
    C^{t}_{k,\Omega}
    \right).
    \label{eq:supp_same_index_corr}
\end{equation}
As a reference, the shuffled correlation pairs each RGB coefficient channel with a permuted infrared atom index
\begin{equation}
    \rho_{\mathrm{shuf}}(\Omega)
    =
    \frac{1}{K}
    \sum_{k=1}^{K}
    \operatorname{Corr}
    \left(
    C^{r}_{k,\Omega},
    C^{t}_{\pi(k),\Omega}
    \right),
    \label{eq:supp_shuffled_corr}
\end{equation}
where $\operatorname{Corr}$ denotes Pearson correlation after flattening the selected spatial responses, and $\pi$ is a random permutation of the infrared atom indices shared by the compared variants; statistics are reported over 50 such permutations. This reference measures direct index accessibility without introducing post-hoc channel matching, matching the way BiGCMI and SDAF consume the coefficient maps. The correlation gap is then
\begin{equation}
    \operatorname{Gap}(\Omega)
    =
    \rho_{\mathrm{same}}(\Omega)
    -
    \rho_{\mathrm{shuf}}(\Omega).
    \label{eq:supp_corr_gap}
\end{equation}
Gap-FG and Gap-All use foreground regions and all spatial locations, respectively. They diagnose the availability of correspondence at the native shared indices and are not intended as permutation-invariant estimates of the best possible matching between independently learned dictionaries.

Let $A^{q}\in\mathbb{R}_{+}^{K\times H\times W}$ denote the nonnegative coefficient activation tensor of modality $q$. FG Energy measures the fraction of total RGB-infrared coefficient activation located inside ground-truth boxes
\begin{equation}
    E_{\mathrm{FG}}
    =
    \frac{
    \displaystyle
    \sum_{q\in\{r,t\}}
    \sum_{u\in\Omega_{\mathrm{FG}}}
    \sum_{k=1}^{K}
    A^{q}_{k,u}
    }{
    \displaystyle
    \sum_{q\in\{r,t\}}
    \sum_{u\in\Omega_{\mathrm{All}}}
    \sum_{k=1}^{K}
    A^{q}_{k,u}
    }.
    \label{eq:supp_fg_energy}
\end{equation}

As shown in Table~\ref{tab:diag_shuffle_alignment}, the shared dictionary increases the mean Gap-FG from 0.0322 to 0.0540 and the mean Gap-All from 0.0336 to 0.0691 relative to separate dictionaries, with a positive paired difference in all 50 permutations. It also increases FG Energy from 0.5834 to 0.6597. Because the same shuffled references are used for both variants, the comparison directly evaluates the operational property required by the proposed modules: whether equal-index channels provide readily usable cross-modal correspondence without an additional mapping stage. The larger gaps and foreground concentration support the shared dictionary as an index-compatible coordinate system for direct coefficient-level imputation and fusion.

\begin{table}[tbp]
	\centering
	{\footnotesize
		\setlength{\tabcolsep}{3.0pt}
		\begin{tabular*}{\linewidth}{@{\extracolsep{\fill}}lccc@{}}
			\toprule
			Dictionary
			& Gap-FG $\uparrow$
			& Gap-All $\uparrow$
			& FG Energy $\uparrow$ \\
			\midrule
			Separate
			& $0.0322{\pm}0.0030$ & $0.0336{\pm}0.0030$ & 0.5834 \\
			Shared
			& {\boldmath$0.0540{\pm}0.0027$}
			& {\boldmath$0.0691{\pm}0.0040$}
			& \textbf{0.6597} \\
			\midrule
			Paired diff.
			& $0.0219{\pm}0.0039$ & $0.0355{\pm}0.0052$ & 0.0763 \\
			\bottomrule
		\end{tabular*}
	}
	\caption{Shared-index compatibility diagnostics. Gap-FG and Gap-All measure same-index correlation gains over shuffled atom pairs in foreground regions and all locations, respectively, reported as mean$\pm$SD over 50 random atom-index permutations shared by both variants. The paired difference subtracts Separate from Shared under the same permutation and is positive in all 50 permutations in each region. FG Energy is the coefficient-activation fraction within ground-truth boxes and does not depend on the permutation. Variation is over permutation references rather than training seeds; no post-hoc matching is applied.}
	\label{tab:diag_shuffle_alignment}
\end{table}

\subsection{Qualitative Results}

Figure~\ref{fig:supp_additional_qualitative} presents SCAI predictions on LLVIP, VEDAI, and DroneVehicle-OBB under Complete, M-IR, and M-RGB settings. Across the three benchmarks, SCAI maintains largely consistent detections when either modality is unavailable.

\subsection{Coefficient Visualization}

Figure~\ref{fig:coefficient_visualization} compares modality response maps with coefficient activation maps. The response maps exhibit more diffuse background activation, whereas the coefficient maps concentrate more strongly on pedestrians, vehicles, road boundaries, and other salient scene structures. The RGB and infrared coefficient maps also exhibit more comparable spatial activation patterns than the corresponding raw modality responses. This visualization is consistent with the direct shared-index correspondence and foreground concentration measured above.

\begin{table}[tbp]
\centering
\small
\setlength{\tabcolsep}{2.5pt}
\begin{tabular*}{\linewidth}{@{\extracolsep{\fill}}lcccc@{}}
\toprule
Model & C & M-IR & M-RGB & RM \\
\midrule
SDAF (no imputation) & 87.9 & 57.8 & 48.4 & 52.1 \\
Pair Copy & 85.3 & 76.4 & 67.8 & 70.2 \\
Direct & 87.1 & 76.3 & 68.1 & 72.1 \\
Direct-gate & 87.97 & 76.86 & 68.40 & 71.82 \\
SCAI & 88.5 & 79.2 & 70.3 & 73.1 \\
\bottomrule
\end{tabular*}
\caption{C denotes Complete. M$^3$FD AP50 under the shared training recipe. Pair Copy duplicates the available code and mass; Direct enhances observed features; Direct-gate changes only fusion-weight generation.}
\label{tab:supp_controls}
\end{table}

\section{Additional Controls and Resource Accounting}

\subsection{Copying and Direct Observed-Feature Enhancement}
Table~\ref{tab:supp_controls} compares controls with the SCAI backbone, training schedule, and sample-level Complete/M-IR/M-RGB probabilities of $0.8/0.1/0.1$. SDAF without imputation provides a modality-dropout control under this same training distribution. Pair Copy substitutes the available coefficient code and mass into the missing position and is trained as a detection control. Direct replaces BiGCMI with an equally sized observed-feature enhancement block. On M$^3$FD, Direct obtains Complete/M-IR/M-RGB/RM AP50 of 87.1/76.3/68.1/72.1, versus SCAI's 88.5/79.2/70.3/73.1. Pair Copy obtains 85.3/76.4/67.8/70.2 in the same four states. These controls distinguish learned cross-modal prediction from missing-state exposure, pair duplication, and additional observed-side capacity.

Both SCAI and Direct contain 45.835M parameters and use 164.9163 counted core GFLOPs in each state at $640\times640$. The core profile uses evaluation mode at batch size 1 with unfused FP32 models and PyTorch FlopCounterMode for convolution and matrix operations, counts one multiply--accumulate as two FLOPs, and includes dictionary encoding and decoding. Activation and normalization operations are estimated separately; including those estimates yields a reported compute difference of 0.00613\%. The two directional modules together use 82,130 parameters and 0.36864 core GFLOPs, or 0.179\% and 0.224\% of the model totals. These shares concern the predictors alone. The default-counter M$^3$FD profile is 156.7107 GFLOPs. This separately reported profile is not used to calculate the matched-control resource comparisons. The matched Direct comparison and progressive controls below consistently use the counted core convention. Dataset-specific OBB/HBB benchmark profiles retain their original counting conventions; these totals are not substituted across model configurations or counting scopes.

The profiled implementation executes both backbones and directional modules in all states, with availability determining which pairs enter fusion. Complete inputs retain their observed pairs. Independently trained SCAI and Direct models can therefore have different Complete AP even though their imputed outputs are unused in that state: their shared representations are learned under different joint training objectives.

\begin{table*}[tbp]
\centering
\small
\begin{tabular*}{\linewidth}{@{\extracolsep{\fill}}lrrrr@{}}
\toprule
Configuration & M-IR AP50 & Gain vs control & Params (M) & Core GFLOPs \\
\midrule
Detector-level DCMIF-style & 71.3 & -- & 55.846 & 220.3624 \\
+ Code--mass interface/SDAF (copied mass) & 76.8 & +5.5 & 54.929 & 215.8132 \\
+ Learned mass correction & 77.9 & +6.6 & 54.969 & 215.9901 \\
Full SCAI & 79.2 & +7.9 & 45.835 & 164.9163 \\
\bottomrule
\end{tabular*}
\caption{Progressive native-M-IR controls. The three control stages retain DCMIF-style prediction. The separate Full SCAI row is not a further single-factor ablation. Core GFLOPs use the same controlled profiling convention.}
\label{tab:supp_progressive}
\end{table*}

\subsection{Progressive Detector-Level DCMIF-Style Comparison}
Table~\ref{tab:supp_progressive} uses three runs with the same training budget on M$^3$FD native M-IR. The control retains DCMIF-style coefficient prediction at detector level. The first extension changes the interface and SDAF jointly, retaining copied mass. The next extension adds learned mass correction. Their AP gains are 5.5 and 1.1 points, respectively. The 77.9-AP stage uses 1.57\% fewer parameters and 1.98\% fewer core GFLOPs than the control. Full SCAI is a separate complete-model reference. Since the control already operates at detector level, this series measures the added code--mass fusion design rather than an isolated image-to-feature-level transition.

\subsection{Direct Fusion Gate}
Direct-gate retains the coefficient predictor, paired code supervision, BiGCMI spatial update gate, and downstream SDAF composition. Only missing-state weight generation changes: a head with the same structure and parameter count as the mass head receives the observed code and directly predicts a sigmoid weight for the imputed side, with its complement weighting the observed side. These weights apply to both coefficient composition and the observed residual. Complete-state weighting remains based on the observed masses. Direct-gate scores 76.9/68.4 M-IR/M-RGB AP50, versus 79.2/70.3 for SCAI. This comparison supports the detection utility of bounded mass-based parameterization; the gate is optimized for task utility as described in Eq.~\eqref{eq:supp_mass_gate}.

\subsection{Fixed-Checkpoint Bypass Evaluation}
We compare normal fusion, always bypassing the imputed contribution, and selective bypass on three fixed SCAI checkpoints (runs 0, 1, and 2), without retraining. Each checkpoint is evaluated on the same 630 M$^3$FD test pairs. RM uses partition seed 2026, with 315 images assigned to each missing condition. Selective bypass uses the mean imputed-side SDAF weight as a contribution proxy: spatial averages are computed at each P3--P5 scale and then averaged with equal scale weights. For each run and missing direction, candidate thresholds are the validation-score 10th, 25th, 50th, 75th, and 90th percentiles, together with never/always bypass. Validation AP50 selects the threshold; ties favor fewer bypasses. Thresholds are frozen before test evaluation. A score strictly below the threshold triggers bypass, and invalid scores trigger bypass. Table~\ref{tab:supp_bypass} shows that normal fusion yields the highest mean AP50 among these policies. The policy tests whether reducing contributions with low learned fusion weights improves detection.

\begin{table}[!t]
\centering
\small
\setlength{\tabcolsep}{4pt}
\begin{tabular*}{\linewidth}{@{\extracolsep{\fill}}lccc@{}}
\toprule
Policy & M-IR & M-RGB & RM \\
\midrule
Normal Full & $79.21\pm0.21$ & $70.31\pm0.22$ & $73.13\pm0.31$ \\
Always bypass & $77.57\pm0.18$ & $68.69\pm0.16$ & $70.38\pm0.27$ \\
Selective bypass & $78.41\pm0.37$ & $69.03\pm0.50$ & $72.03\pm0.41$ \\
\bottomrule
\end{tabular*}
\caption{M$^3$FD AP50, mean$\pm$SD across the three SCAI checkpoints of Table~\ref{tab:supp_main_sd}. Every policy uses the same checkpoint within a run. All thresholds are selected on validation data.}
\label{tab:supp_bypass}
\end{table}

\section{Prediction Fidelity and Coordinate Stability}

\begin{table*}[tbp]
\centering
\small
\begin{tabular*}{\linewidth}{@{\extracolsep{\fill}}llcccc@{}}
\toprule
Region & Prediction & Copy MAE & Predicted MAE & Copy cosine & Predicted cosine \\
\midrule
All & RGB$\rightarrow$IR & 0.00506 & 0.00456 & 0.9208 & 0.9453 \\
All & IR$\rightarrow$RGB & 0.00506 & 0.00460 & 0.9208 & 0.9351 \\
Foreground & RGB$\rightarrow$IR & 0.00702 & 0.00611 & 0.9161 & 0.9309 \\
Foreground & IR$\rightarrow$RGB & 0.00702 & 0.00621 & 0.9161 & 0.9260 \\
\bottomrule
\end{tabular*}
\caption{Observed-versus-imputed code diagnostics on M$^3$FD validation. The copy reference compares the paired observed RGB and IR codes at the same coordinates. Errors and cosine similarities are dimensionless.}
\label{tab:supp_code_error}
\end{table*}

\subsection{Observed and Imputed Code Comparison}
On 630 M$^3$FD validation pairs, we compare predicted codes against their observed targets and use the source code as a copying reference. Results are aggregated over P3--P5 with spatial-position weighting. Table~\ref{tab:supp_code_error} reports both whole-image and foreground measurements from a fixed checkpoint. Lower MAE and higher cosine similarity in both directions show that learned updates move the representation closer to the target than source copying. This diagnostic evaluates code fidelity and is distinct from training the Pair Copy detector. It does not measure mass reconstruction error: the mass head is trained for detection-based fusion weighting.

\subsection{Input and Training-Stage Diagnostics}
FG Gap is the same-index foreground correlation minus the shuffled-index correlation, as defined in Eq.~\eqref{eq:supp_corr_gap}; permutation statistics are reported in Table~\ref{tab:diag_shuffle_alignment}.

Across valid P3--P5 input diagnostics, FG Gap is positive in 96.77--99.52\% of images, with valid-image coverage of 73.81--99.68\%. At sampled training epochs 26, 76, 126, and 150, the per-scale P3--P5 foreground gaps remain positive in the range 0.07377--0.18763. Table~\ref{tab:supp_area_prior} compares foreground energy with the uniform reference given by the fraction of spatial area covered by ground-truth boxes. The P3/P4/P5 excesses are 2.87/3.27/3.63 percentage points. Together with target-code fidelity, these analyses support task-related RGB--IR correspondence across inputs and sampled training stages. The independently learned dictionary control retains same-index fusion without an additional atom-matching operator, so its results concern directly usable index correspondence within this pathway.

\begin{table}[!t]
\centering
\small
\setlength{\tabcolsep}{4pt}
\begin{tabular*}{\linewidth}{@{\extracolsep{\fill}}lc@{}}
\toprule
Feature scale & FG energy minus area prior (pp) \\
\midrule
P3 & 2.87 \\
P4 & 3.27 \\
P5 & 3.63 \\
\bottomrule
\end{tabular*}
\caption{Foreground-energy enrichment over the matched uniform reference. The area prior is the fraction of spatial area covered by ground-truth boxes at the corresponding feature scale. Positive differences indicate concentration beyond foreground area alone.}
\label{tab:supp_area_prior}
\end{table}

\section{Parameter Sensitivity}
Table~\ref{tab:supp_sensitivity} evaluates dictionary size and sparse-threshold trainability on M$^3$FD test. The default P3/P4/P5 atom counts of 96/96/128 outperform the tested half and double configurations in all states. The dictionary-size diagnostic uses seed 2026 and 150 training epochs. In the separate threshold diagnostic, learning $\rho$ also exceeds fixed values 0.02 and 0.10. The learned variant initializes $\rho$ at 0.05; the fixed variants freeze it. All three initialize $\tau$ at 0.20 and learn it through $\exp(\log\tau)$ clipped to $[0.02,2.0]$. Temperature $\tau$ remains learnable in every threshold variant, so these comparisons do not constitute a separate temperature-initialization sweep. The configurations are evaluated with the same training recipe and do not redefine the validation-based selection of $\lambda_{\rm im}$.

\begin{table}[tbp]
\centering
\small
\begin{tabular*}{\linewidth}{@{\extracolsep{\fill}}lcccc@{}}
\toprule
Configuration & Complete & M-IR & M-RGB & RM \\
\midrule
$K/2$ & 87.6 & 78.5 & 68.2 & 72.1 \\
$K$ (96/96/128) & 88.5 & 79.2 & 70.3 & 73.1 \\
$2K$ & 87.8 & 78.3 & 67.5 & 71.6 \\
\midrule
Fixed $\rho=0.02$ & 87.2 & 78.2 & 67.8 & 71.1 \\
Fixed $\rho=0.10$ & 87.6 & 78.6 & 68.6 & 71.9 \\
Learned $\rho$ & 88.5 & 79.2 & 70.3 & 73.1 \\
\bottomrule
\end{tabular*}
\caption{Single-run M$^3$FD sensitivity diagnostics (AP50). $K$ denotes the three-scale atom-count configuration. The repeated default row is a reference, not evidence of extra independent runs.}
\label{tab:supp_sensitivity}
\end{table}

\begin{table*}[!t]
\centering
\small
\setlength{\tabcolsep}{4pt}
\begin{tabular*}{\linewidth}{@{\extracolsep{\fill}}lcccc@{}}
\toprule
Dataset & Complete & M-IR & M-RGB & RM \\
\midrule
M$^3$FD & $88.5\pm0.298$ & $79.2\pm0.205$ & $70.3\pm0.218$ & $73.1\pm0.309$ \\
DroneVehicle-OBB & $85.0\pm0.217$ & $76.2\pm0.276$ & $77.3\pm0.229$ & $76.8\pm0.253$ \\
VEDAI & $92.3\pm0.156$ & $75.7\pm0.186$ & $72.3\pm0.206$ & $72.6\pm0.178$ \\
LLVIP & $98.36\pm0.26$ & $88.51\pm0.46$ & $96.47\pm0.28$ & $91.93\pm0.31$ \\
\bottomrule
\end{tabular*}
\caption{SCAI AP50, mean$\pm$SD over three independent training runs. The LLVIP results use the same checkpoint across states within each run; its SD is the sample SD across runs 0, 1, and 2.}
\label{tab:supp_main_sd}
\end{table*}

\begin{table*}[!t]
\centering
\small
\setlength{\tabcolsep}{2.5pt}
\begin{tabular*}{\linewidth}{@{\extracolsep{\fill}}lccccccc@{}}
\toprule
Run & \makecell{Full test\\Complete} & \makecell{Full test\\M-IR} & \makecell{Full test\\M-RGB} & \makecell{RM subset\\M-IR} & \makecell{RM subset\\M-RGB} & \makecell{Mean\\SubsetAP} & Pooled RM \\
\midrule
0 & 98.66 & 89.01 & 96.75 & 88.85 & 95.97 & 92.41 & 92.22 \\
1 & 98.18 & 88.43 & 96.20 & 88.01 & 96.02 & 92.01 & 91.96 \\
2 & 98.25 & 88.10 & 96.45 & 87.64 & 95.43 & 91.53 & 91.60 \\
\midrule
Mean$\pm$SD & $98.36\pm0.26$ & $88.51\pm0.46$ & $96.47\pm0.28$ & $88.17\pm0.62$ & $95.80\pm0.33$ & $91.99\pm0.44$ & $91.93\pm0.31$ \\
\bottomrule
\end{tabular*}
\caption{LLVIP SCAI AP50 for runs 0--2. Each run uses one checkpoint for all evaluations. Full-test directional evaluations and the actual RM subsets use different image sets. MeanSubsetAP averages the two actual subset APs. The final row preserves the recorded mean and SD summaries; individual-run APs are displayed to two decimals.}
\label{tab:supp_rm_decomposition}
\end{table*}

\section{Interpreting Random-Missing Evaluation}
RM computes AP after merging predictions from the fixed M-IR/M-RGB partition. As AP depends on confidence ordering, RM reflects both detection within each state and score ranking across states. We distinguish the average of the two full-test directional APs, the average AP of the two actual RM subsets (MeanSubsetAP), and pooled RM AP. On LLVIP, the fixed partition assigns 1,731 images with 4,160 ground-truth boxes to M-IR and 1,732 images with 4,142 boxes to M-RGB (partition seed 2026). Table~\ref{tab:supp_rm_decomposition} reports the SCAI subset results for each run. The full-test directional mean is 92.49, whereas MeanSubsetAP and pooled RM are 91.99 and 91.93. This comparison makes the distinction between image-set composition and pooled score ranking explicit.

Table~\ref{tab:supp_rm_scarf_comparison} provides the corresponding LLVIP comparison with Scarf-DETR.

\begin{table}[tbp]
\centering
\small
\setlength{\tabcolsep}{5pt}
\begin{tabular*}{\linewidth}{@{\extracolsep{\fill}}lcc@{}}
\toprule
Method & MeanSubsetAP & Pooled RM \\
\midrule
SCAI & $91.99\pm0.44$ & $91.93\pm0.31$ \\
Scarf-DETR & $95.51\pm0.62$ & 80.8 \\
\bottomrule
\end{tabular*}
\caption{LLVIP AP50 on the fixed RM partition. MeanSubsetAP averages AP computed separately on its M-IR and M-RGB subsets; pooled RM computes AP after merging their predictions. Available run standard deviations are shown. The SCAI row repeats the aggregate results in Table~\ref{tab:supp_rm_decomposition}.}
\label{tab:supp_rm_scarf_comparison}
\end{table}

For reproduced Scarf-DETR runs, the full-test directional averages for SCAI versus Scarf-DETR are 74.0 versus 68.4 on VEDAI and 76.4 versus 72.8 on DroneVehicle-HBB. These statistics complement pooled RM without attributing every pooled-AP difference exclusively to calibration.

\begin{table}[tbp]
\centering
\small
\setlength{\tabcolsep}{2.5pt}
\begin{tabular*}{\linewidth}{@{\extracolsep{\fill}}rrrrrr@{}}
\toprule
Shift (px) & All & Small & Med. & Large & Drop \\
\midrule
0 & 88.5 & 73.3 & 93.1 & 97.7 & -- \\
2 & 84.7 & 68.9 & 92.7 & 97.8 & 3.8 \\
4 & 81.3 & 60.2 & 92.0 & 98.0 & 7.2 \\
8 & 75.6 & 50.4 & 85.5 & 97.8 & 12.9 \\
16 & 64.1 & 42.4 & 65.8 & 92.1 & 24.4 \\
\bottomrule
\end{tabular*}
\caption{Registration sensitivity on M$^3$FD Complete. One-decimal AP50 is displayed; drops are calculated from the unrounded supplied results. This is a fixed-checkpoint perturbation analysis.}
\label{tab:supp_registration}
\end{table}

\section{Registration Sensitivity}
We evaluate SCAI on the M$^3$FD test set in Complete mode at $640\times640$, using the checkpoint corresponding to the main results. The zero-shift reference is 88.51 AP50. Controlled IR shifts reduce AP50 by 3.8, 7.2, 12.9, and 24.4 points at 2, 4, 8, and 16 pixels, respectively (Table~\ref{tab:supp_registration}). Small targets show the largest reduction at each shift. This experiment quantifies the spatial-registration assumption of same-coordinate fusion and motivates explicit geometric alignment when sensors are displaced.

\section{Repeated-Run Statistics}
\begin{table*}[!t]
\centering
\small
\setlength{\tabcolsep}{4pt}
\begin{tabular*}{\linewidth}{@{\extracolsep{\fill}}lccccc@{}}
\toprule
Dataset & Method & Complete & M-IR & M-RGB & RM \\
\midrule
M$^3$FD & DCMIF & $86.6\pm0.364$ & $70.4\pm0.378$ & $28.6\pm0.381$ & $48.7\pm0.365$ \\
 & MFH-NAS & $88.2\pm0.386$ & $66.4\pm0.324$ & $33.3\pm0.359$ & $47.9\pm0.331$ \\
 & OAFA & $83.6\pm0.372$ & $27.1\pm0.318$ & $37.7\pm0.351$ & $31.5\pm0.338$ \\
 & CMVQ & $78.9\pm0.316$ & $77.8\pm0.325$ & $38.4\pm0.343$ & $53.7\pm0.352$ \\
 & AUNet & $84.1\pm0.337$ & $70.6\pm0.369$ & $41.9\pm0.356$ & $54.3\pm0.362$ \\
 & FD$^2$-Net & $83.5\pm0.315$ & $52.8\pm0.321$ & $37.6\pm0.334$ & $39.3\pm0.327$ \\
\midrule
DroneVehicle-OBB & DCMIF & $84.0\pm0.263$ & $69.7\pm0.287$ & $45.8\pm0.231$ & $59.4\pm0.275$ \\
 & MFH-NAS & $79.9\pm0.394$ & $63.4\pm0.348$ & $35.2\pm0.339$ & $53.1\pm0.352$ \\
 & OAFA & $80.4\pm0.356$ & $63.4\pm0.367$ & $41.6\pm0.378$ & $52.8\pm0.341$ \\
 & CMVQ & $79.6\pm0.324$ & $74.8\pm0.319$ & $33.4\pm0.356$ & $53.6\pm0.326$ \\
 & AUNet & $83.2\pm0.278$ & $64.8\pm0.285$ & $46.5\pm0.296$ & $56.5\pm0.291$ \\
 & FD$^2$-Net & $81.0\pm0.273$ & $64.3\pm0.265$ & $41.7\pm0.277$ & $53.7\pm0.259$ \\
\midrule
VEDAI & DCMIF & $86.2\pm0.287$ & $71.9\pm0.216$ & $41.0\pm0.223$ & $37.9\pm0.232$ \\
 & MFH-NAS & $89.9\pm0.251$ & $62.1\pm0.231$ & $36.5\pm0.209$ & $48.1\pm0.211$ \\
 & OAFA & $87.8\pm0.235$ & $64.3\pm0.253$ & $43.8\pm0.236$ & $53.2\pm0.227$ \\
 & CMVQ & $88.3\pm0.273$ & $73.8\pm0.327$ & $30.5\pm0.259$ & $51.6\pm0.275$ \\
 & AUNet & $87.3\pm0.261$ & $72.8\pm0.229$ & $42.6\pm0.206$ & $56.8\pm0.217$ \\
 & FD$^2$-Net & $83.7\pm0.228$ & $54.1\pm0.236$ & $29.3\pm0.247$ & $40.2\pm0.241$ \\
\midrule
LLVIP & DCMIF & $96.8\pm0.121$ & $23.4\pm0.156$ & $92.7\pm0.151$ & $76.0\pm0.135$ \\
 & MFH-NAS & $96.1\pm0.255$ & $50.3\pm0.290$ & $91.4\pm0.337$ & $73.1\pm0.563$ \\
 & OAFA & $97.6\pm0.154$ & $26.2\pm0.197$ & $93.7\pm0.253$ & $62.5\pm0.216$ \\
 & CMVQ & $91.7\pm0.279$ & $60.4\pm0.241$ & $59.3\pm0.267$ & $61.9\pm0.129$ \\
 & AUNet & $95.4\pm0.163$ & $26.4\pm0.132$ & $92.9\pm0.146$ & $63.5\pm0.123$ \\
 & FD$^2$-Net & $96.2\pm0.139$ & $37.8\pm0.227$ & $91.9\pm0.216$ & $67.2\pm0.205$ \\
\bottomrule
\end{tabular*}
\caption{AP50, mean$\pm$SD across three independent runs for the six YOLO-compatible re-implementations. The training and zero-image fallback protocols are specified in the experimental setup. SCAI statistics are reported separately in Table~\ref{tab:supp_main_sd}. SDs are in AP percentage points.}
\label{tab:supp_baseline_sd}
\end{table*}
Table~\ref{tab:supp_main_sd} reports SCAI mean$\pm$SD across the four benchmarks, and Table~\ref{tab:supp_baseline_sd} supplies the corresponding statistics for the six YOLO-compatible baselines. Table~\ref{tab:supp_component_sd} complements the main component and representation comparisons. The dense-residual, regularization, and gate/mass ablation tables also include the reported three-run SDs. These values describe variation across training runs; permutation variability and fixed-checkpoint perturbations are evaluated separately.

\begin{table*}[!t]
\centering
\small
\setlength{\tabcolsep}{4pt}
\begin{tabular*}{\linewidth}{@{\extracolsep{\fill}}lcccc@{}}
\toprule
Variant & Complete & M-IR & M-RGB & RM \\
\midrule
Baseline & $85.4\pm0.270$ & $53.9\pm0.303$ & $27.6\pm0.273$ & $34.5\pm0.265$ \\
+ SDAF & $87.9\pm0.248$ & $57.8\pm0.220$ & $48.4\pm0.238$ & $52.1\pm0.227$ \\
+ SDAF + CMI (RGB$\rightarrow$IR) & $88.2\pm0.260$ & $66.3\pm0.232$ & $50.7\pm0.277$ & $56.1\pm0.239$ \\
+ SDAF + CMI (IR$\rightarrow$RGB) & $88.1\pm0.281$ & $59.7\pm0.233$ & $53.5\pm0.249$ & $55.1\pm0.217$ \\
+ SDAF + BiGCMI (SCAI) & $88.5\pm0.298$ & $79.2\pm0.205$ & $70.3\pm0.218$ & $73.1\pm0.309$ \\
\midrule
Common dense fusion & $86.1\pm0.275$ & $62.9\pm0.288$ & $61.2\pm0.274$ & $60.7\pm0.253$ \\
Separate dictionaries & $87.8\pm0.283$ & $59.1\pm0.259$ & $46.6\pm0.236$ & $52.5\pm0.221$ \\
Shared dictionary (SCAI) & $88.5\pm0.298$ & $79.2\pm0.205$ & $70.3\pm0.218$ & $73.1\pm0.309$ \\
\bottomrule
\end{tabular*}
\caption{M$^3$FD component and representation ablations, mean$\pm$SD across three independent training runs. These rows supplement main-paper Tables 3 and 5. Repeated SCAI rows refer to the common reference.}
\label{tab:supp_component_sd}
\end{table*}

\bibliography{aaai2027}